\documentclass{article} %
\usepackage{iclr2027_conference,times}

\usepackage{amsmath,amsfonts,bm}

\def\eqref#1{equation~\ref{#1}}

\def\1{\bm{1}}

\DeclareMathAlphabet{\mathsfit}{\encodingdefault}{\sfdefault}{m}{sl}
\SetMathAlphabet{\mathsfit}{bold}{\encodingdefault}{\sfdefault}{bx}{n}

\usepackage{hyperref}
\usepackage{url}

\usepackage{subcaption}
\usepackage{graphicx}
\usepackage{array}
\usepackage{wrapfig}
\usepackage{tabularx}
\usepackage{booktabs}
\usepackage{makecell}
\usepackage{comment}
\usepackage{wrapfig}
\usepackage{bbm}
\usepackage{tikz}
\usepackage{caption}
\usepackage{multirow}
\usepackage[dvipsnames]{xcolor}
\usepackage[most]{tcolorbox}
\usepackage{ntheorem}
\usepackage{amsmath}
\usepackage{mathtools}
\usepackage{cleveref}
\usepackage{booktabs}
\usepackage{longtable}
\usepackage{titletoc}
\usepackage{soul}
\usepackage{pifont}

\newcommand{\checkmarkcell}{\ding{51}}
\newcommand{\crossmarkcell}{\ding{55}}

\newtheorem{theorem}{Theorem}
\newtheorem{proposition}[theorem]{Proposition}

\newcommand{\fact}{\mathit{f}}
\newcommand{\questionset}{Q}
\newcommand{\answerset}{A}
\newcommand{\knowledge}{K}
\newcommand{\query}{q}
\newcommand{\answer}{a}
\newcommand{\checkpoint}{\theta}
\newcommand{\numfacts}{N}
\newcommand{\numcheckpoints}{T}
\newcommand{\counts}{C}

\newcommand{\budget}{k}
\newcommand{\bits}{b}

\newcommand{\add}[1]{{#1}}

\renewcommand{\cite}{\citep}

\newcommand{\smalltt}[1]{{\small\texttt{#1}}}

\newtcolorbox{examplebox}[2]{%
  colback=gray!8,
  colframe=gray!45,
  boxrule=0.6pt,
  arc=3pt,
  left=8pt,
  right=8pt,
  top=8pt,
  bottom=8pt,
  before upper={%
    \noindent
    \textbf{Model:}~#1\qquad
    \textbf{Benchmark:}~#2\par\medskip
  },
}
\newtcolorbox{querybox}{%
  title=Query,
  fonttitle=\bfseries,
}
\newtcolorbox{correctanswerbox}[1]{%
  title={\textbf{Checkpoint:} #1\hfill Correct},
  colback=green!5,%
  colframe=green!50!black%
}
\newtcolorbox{wronganswerbox}[1]{%
  title={\textbf{Checkpoint:} #1\hfill Wrong},
  colback=red!5,%
  colframe=red!60!black%
}

\crefname{figure}{Figure}{Figures}
\Crefname{figure}{Figure}{Figures}
\crefname{section}{Section}{Sections}
\Crefname{section}{Section}{Sections}
\crefname{table}{Table}{Tables}
\Crefname{table}{Table}{Tables}
\crefname{appendix}{Appendix}{Appendices}
\Crefname{appendix}{Appendix}{Appendices}
\crefname{equation}{Eq.}{Eqs.}
\Crefname{equation}{Eq.}{Eqs.}

\newcolumntype{Y}{>{\centering\arraybackslash}X} %
\newcolumntype{C}[1]{>{\centering\arraybackslash}p{#1}} %
\newcolumntype{L}[1]{>{\raggedright\arraybackslash}p{#1}} %
\newcolumntype{R}[1]{>{\raggedleft\arraybackslash}p{#1}} %

\newcommand{\circled}[1]
{
  \ifnum#1>9
    {\tikz[baseline=(char.base)]{
            \node[double,scale=0.665,shape=circle,draw,inner sep=2pt] (char) {#1};}}
  \else
    {\tikz[baseline=(char.base)]{
            \node[double,scale=0.65,shape=circle,draw,inner sep=2pt] (char) {#1};}}
  \fi
}

\theoremseparator{:}
\newtheorem*{hyp*}{Hypothesis \protect\hypnumber} %

\newcommand{\hypnumber}{}

\newenvironment{proof}[1][Proof]{%
  \par\noindent\textit{#1.}\ %
}{%
  \hfill$\square$\par\medskip%
}

\title{Did Your LLM Really Forget? Measuring Factual Recall During LLM Post-Training}

\author{Thomas De Min$^{1,\dagger}$, Dawid J.~Kopiczko$^{2}$, St\'ephane Lathuili\`ere$^{3}$, Elisa Ricci$^{1,4}$, \\
\textbf{Massimiliano Mancini$^{1}$, Yuki M.~Asano$^{2}$} \\
$^{1}$University of Trento \quad
$^{2}$University of Technology Nuremberg \quad \\
$^{3}$Inria, Univ. Grenoble Alpes, CNRS, LJK \quad 
$^{4}$Fondazione Bruno Kessler
}

\iclrfinalcopy %
\begin{document}

\maketitle

\begin{abstract}
    Post-training shapes LLM behavior, e.g., by aligning models with user preferences and scaling test-time compute through long reasoning trajectories.
    While post-training rarely teaches models new facts about the world, it might induce forgetting of factual knowledge acquired during pretraining.
    Previous studies of this phenomenon either rely on aggregate measures that mask individual facts or compare only two checkpoints.
    We propose a different way to approach this problem, investigating how the probability of recalling individual facts is altered across the entire post-training trajectory. 
    Using repeated rollouts across intermediate checkpoints, we show that individual facts' recall probabilities fluctuate substantially during post-training, repeatedly increasing and decreasing even when aggregate accuracy remains relatively stable.
    Although changes in the underlying probability of recalling each fact largely explain the magnitude of these fluctuations, sampling variability alone produces a large share of disappearances and reappearances.
    Thus, we show that prior methods can substantially overestimate persistent knowledge loss.
    Finally, we derive a certified lower bound on factual knowledge loss, measured in bits.
    We show that our metric is more consistent than existing ones and can be easily extended to account for recall fluctuations. {\renewcommand\thefootnote{}\footnotetext{$^\dagger$ Corresponding author: \texttt{thomas.demin@unitn.it}.}}
    
\end{abstract}

\section{Introduction}
\label{sec:1_introduction}

Modern training pipelines for Large Language Models (LLMs) are split into a pretraining and a post-training stage~\citep{yang2025qwen3,olmo2025olmo}, with the two having different objectives. %
During pretraining, randomly initialized LLMs acquire language structure, in-context learning behavior~\citep{brown2020language}, general task capabilities~\citep{ouyang2022training}, and large-scale world knowledge~\citep{petroni2019language}.
Post-training, instead, alters the model's default behavior, e.g., following answer templates~\citep{touvron2023llama} and instructions~\citep{ouyang2022training}, satisfying human preferences~\citep{ouyang2022training,rafailov2023direct}, and reasoning through long trajectories~\citep{wei2022chain,guo2025deepseek}.
The common view is therefore that \textit{post-training reshapes how a model elicits and expresses what it already knows}~\citep{zhou2023lima,jiang2024instruction}, rather than acting as a source of broad factual knowledge~\citep{gekhman2024does,jiang2024instruction}. 

A post-training side effect is that it can inadvertently alter the model's capabilities, overwriting what it has learned during pretraining. 
For instance, it may reduce its ability to use tools or to recall facts. 
This phenomenon, known as catastrophic forgetting ~\citep{wallat2020bertnesia,ghosal2024understanding}, causes performance degradation that can undermine the model's reliability during deployment. 
Monitoring and flagging forgetting as early as possible \textit{during} training is desirable to mitigate this harmful side-effect, %
avoiding further expenses (e.g., re-training) later in the development process.

\begin{figure}
    \centering
    \includegraphics[width=\linewidth]{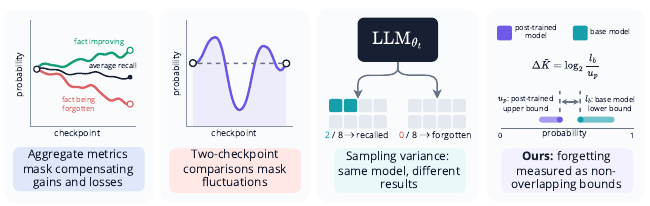}
    \caption{
        \textbf{Challenges in measuring forgetting.} {From left to right, we show that (i) aggregate metrics can mask compensating gains and losses across facts; (ii) comparing only two checkpoints can hide fluctuations in fact sampling probabilities; (iii) sampling variance can bias forgetting estimates; and (iv) our certified lower bound accounts for sampling and is more robust to fluctuations.}
    }
    \label{fig:teaser}
\end{figure}

To study forgetting, prior work focused on the ability to \textit{recall facts}, e.g., general knowledge we can elicit through multiple-choice QAs, measuring forgetting by comparing a base model with its post-trained counterpart~\citep{du2025post,yuan2024towards,harmon2025mapping,thede2026captrack}.
For instance,~\citet{zhou2023lima} measure aggregate accuracy differences to quantify forgetting.
However, this cannot reveal \textit{compensating gains and losses} among individual facts (\cref{fig:teaser} left).
Instead,~\citet{harmon2025mapping} measures per-question correct-to-incorrect transitions, preserving fact identity.
Yet these works rely on greedy decoding, ignoring \textit{sampling variance} (\cref{fig:teaser} middle--right).
Moreover, comparing two checkpoints, they cannot distinguish \textit{persistent} changes from transient fluctuations along the training trajectory across post-training phases (\cref{fig:teaser} middle--left).

\begin{figure}[tp]
    \centering
    \includegraphics[width=\linewidth]{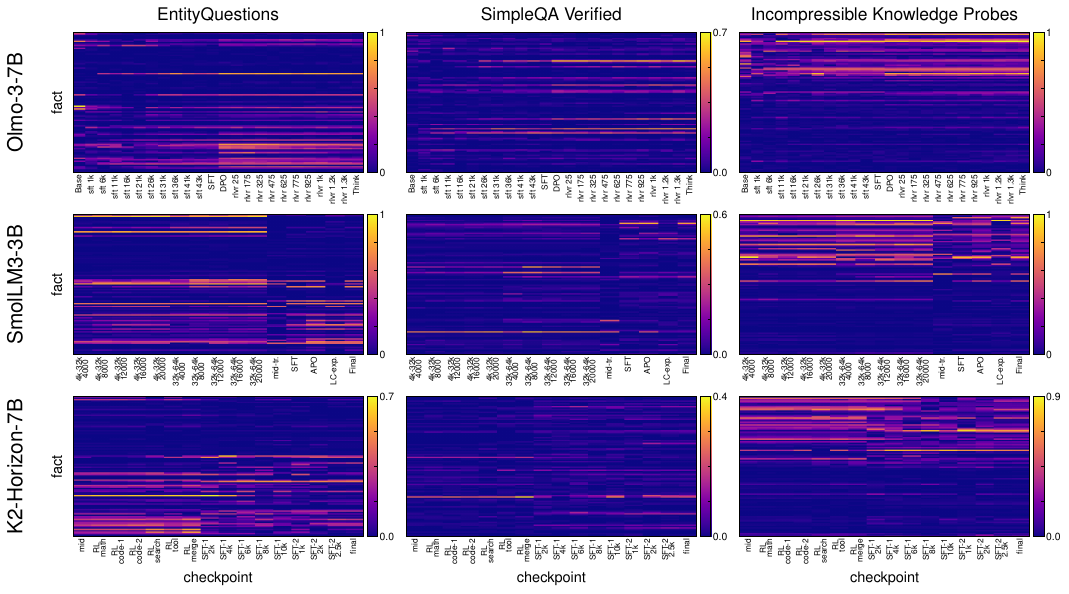}
        \caption{\textbf{Fact recall is unstable.} Color shows individual fact recall \(p_\theta(\fact, \query)\) relative to its minimum across the different post-training checkpoints (x-axis).
        Recall fluctuates throughout post-training, suggesting that comparisons between only two checkpoints cannot reliably measure forgetting.
        }
    \label{fig:knowledge_fluctuations}
\end{figure}

Contrary to prior works, this paper proposes a formal approach for measuring forgetting.
To show that aggregate accuracy can mask gains and losses driven by fluctuations in fact-sampling probabilities, we prompt intermediate post-training checkpoints with challenging questions related to factual knowledge. 
This allows us to analyze the \textit{entire trajectory} of fact recallability.
Our analysis reveals that, while aggregate fact recall accuracy is remarkably steady, individual fact trajectories fluctuate significantly from one checkpoint to another (see~\cref{fig:knowledge_fluctuations}).
This suggests that aggregate accuracy is an \textbf{insufficient forgetting measure}, and fact probabilities \textbf{do not change monotonically}.

However, as fact recall is estimated from finitely many stochastic generations, apparent fluctuations may arise even if the underlying recall probability remains constant.
We therefore simulate these fluctuations via a stationary binomial distribution, showing that sampling variance alone cannot explain the magnitude of the observed fluctuations.
Additionally, we show that sampling variance can account for a substantial, model-dependent share of disappearances and reappearances, suggesting that interpreting a fact not recalled as forgotten can \textbf{overestimate forgetting}.
Indeed, we show that scaling the final model's sampling budget \textit{re-elicits} a substantial fraction of the facts otherwise marked as forgotten.
Finally, we formalize %
a lower bound of the forgotten knowledge, in bits, of the ratio between base and post-trained model sampling probabilities (\cref{fig:teaser} right).
This provides a \textit{conservative estimate} of knowledge loss by assigning a low sampling probability to samples with no correct rollouts, reducing the risk of overestimating forgetting.
We show that our metric is \textit{more consistent} than using binary outcomes and that it can easily be extended to \textit{account for fluctuations}.

Taken together, these results have practical implications. 
Forgetting under finite sampling should not be interpreted as catastrophic forgetting, since (i) increasing the sampling budget can recover many apparently lost facts, and (ii) fact recall probabilities fluctuate and can even increase during post-training. %
These considerations require rethinking not only how we measure forgetting, but also how knowledge fluctuations may impact the effectiveness of unlearning and safety-alignment methods.

In summary, \textbf{our contributions are:} (i) We are the first to track factual recall \emph{along} an LLM post-training trajectory, revealing that it is unstable (fluctuates) for individual facts while aggregate accuracy is generally flat; %
(ii) %
We demonstrate that observed fluctuations are not caused by training data contamination but depend on %
sampling and %
training dynamics; %
(iii) We show that finite sampling can account for \textit{a substantial share} of binary transitions between forgotten and recalled states, making them an unreliable signal of forgetting, and that increasing the sampling budget alone can ``recover'' many apparently forgotten facts. %
(iv) We propose a lower bound that exploits our findings on sampling and trajectory variance (fluctuations) to certify forgetting. 

\section{Related work}
\label{sec:06_related_work}

\paragraph{Factual knowledge estimation.}
A long line of work has investigated how LLMs store and retrieve factual knowledge. 
The CLOZE task masks an answer in a closed-book question and evaluates the fact by the ground-truth answer’s rank \cite{petroni2019language}. 
\citet{dong2023statistical} and \citet{zhao2024matters} extended this paradigm to test robustness across paraphrases and sampled responses. 
Instead, \citet{shin2020autoprompt} asked whether recall failures reflect missing knowledge or ineffective prompting. 
However, \citet{gekhman2025inside} argued that these methods measure only extractable knowledge, since LLMs may internally represent facts they do not reveal. 
At a more fundamental level, \citet{li2026incompressible} and \citet{allen2025physics} showed that knowledge representation is incompressible because model parameters can encode only finite information.
\citet{gekhman2026thinking} further found that reasoning before answering increases correct recall. 
These findings suggest that estimated recall depends on successful elicitation through prompting and inference. 
We argue that output interpretation matters equally. Prior work treats finite response samples as definitive evidence of model knowledge and summarizes it with aggregate accuracy. 
We instead estimate the probability that the model samples a correct answer for each fact, using probability bounds to account for sampling variance.
\add{Thus, we align with the majority of works in the field and measure the extractable knowledge, i.e., the knowledge that is observable from the LLM's output distribution, which is what a user experiences when interacting with LLMs.}

\paragraph{Measuring forgetting.}
Catastrophic forgetting, the degradation of previously acquired knowledge as a model learns new information, is a central challenge in continual learning~\citep{MCCLOSKEY1989109,kirkpatrick2017overcoming}. 
In language models, it can degrade general knowledge and language-generation behavior~\citep{luo2025empirical,he2019analyzing}.
The clear division of labour between pretraining and post-training~\citep{zhou2023lima,jiang2024instruction} is a main source of forgetting.
By comparing models before and after post-training, studies have shown that factual knowledge can be lost or become inaccessible~\citep{wallat2020bertnesia,ghosal2024understanding}. 
Others suggest that factual knowledge changes more slowly than stylistic and topical behavior~\citep{gekhman2024does,ICLR2024_c4de749a}. 
Recently, attention has moved beyond aggregate benchmark differences toward fact-level, or sample-wise, forgetting, measuring correct-to-incorrect transitions, acquisition and loss trajectories, and backward transfer across post-training stages~\citep{harmon2025mapping,hier2026reframing}. 
However, these works neglect sampling variance, consequently overestimating forgetting.
Instead, we estimate a lower bound on knowledge loss, treating facts with no correct sampled rollouts as having low sampling probability.

\section{Factual knowledge instabilities}
\label{sec:3_factual_knowledge_fluctuations}

In this section, we first define factual knowledge estimation (\cref{subsec:3.1_factual_knowledge_estimation}), and show how the factual recall changes across different post-training checkpoints (\cref{subsec:3.2_is_fact_recall_stable}).
Then, we analyze whether these results are linked to data contamination (\cref{subsec:3.3_data_exposure}) or sampling variance (\cref{subsec:3.4_are_fluctuations_caused_by_sampling}).

\subsection{Factual knowledge estimation}
\label{subsec:3.1_factual_knowledge_estimation}
We study how factual knowledge recall changes during post-training, i.e., how reliably knowledge can be elicited from an LLM through closed-book QAs.
Let a fact be represented by \(\fact=(\questionset_\fact,\answerset_\fact)\), where \(\questionset_\fact\) is a set of valid questions that elicit the fact and \(\answerset_\fact\) is the corresponding set of valid answers. 
Let \(\theta\) be the LLM's parameters.
Following~\citet{petroni2019language}, we define \(\operatorname{LLM}_\theta\) knowledge on query \(\query\in\questionset_\fact\) as: \(p_\checkpoint(\fact,\query)\coloneq\Pr_{\answer\sim \operatorname{LLM}_\checkpoint(\cdot\mid\query)}
\!\left[\answer\in\answerset_\fact\right]\), i.e., the probability that the model produces a valid answer.
Since we do not have access to the underlying sampling probability, we follow prior work~\cite{gekhman2026thinking} and estimate $p_\checkpoint(\fact, \query)$ by sampling \(128\) rollouts for the same question, unless stated otherwise, and judge their content.
Full rollout sampling details in~\cref{subsec_appx:answer_extraction_details}.

\subsection{Is factual recall stable?} 
\label{subsec:3.2_is_fact_recall_stable}
We first test whether models' ability to recall individual facts is stable during training (e.g., decreases monotonically) or fluctuates.
To evaluate this, we need models with openly available post-training checkpoints. 
Thus, we test 55 intermediate checkpoints from Olmo-3-7B~\citep{olmo2025olmo}, SmolLM3-3B~\cite{smollm3}, and K2-Horizon-7B~\citep{k2horizon2026} 
(further details in \cref{subsec_appx:evaluated_checkpoints}). 
Test facts are sampled from established data sources, i.e., EntityQuestions (EQ)~\citep{sciavolino2021simple}, SimpleQA Verified (SQA)~\cite{haas2025simpleqa}, and Incompressible Knowledge Probes (IKP)~\citep{li2026incompressible}, which are challenging factual knowledge QA benchmarks of facts mostly retrieved from Wikidata \citep{vrandevcic2014wikidata}.
Additional details in \cref{subsec_appx:benchmarks_details}.

\Cref{fig:knowledge_fluctuations} reports for $100$ \textit{randomly} sampled facts the recall probability (\(p_\theta\)) across the post-training trajectory.
We excluded facts for which models always answer correctly or always answer incorrectly, as these samples are either too easy or likely unknown to the model throughout post-training.
In Olmo-3-7B, the transition from SFT to DPO~\citep{rafailov2023direct} is particularly marked in EntityQuestions, with multiple facts 
increasing recallability after the change.
Similarly, SmolLM3-3B heatmaps clearly show marked transitions from the ``$4$k-to-$32$k'' long-context extension to the ``$32$k-to-$64$k'', as well as each post-training stage.

\begin{figure}[tp]
    \begin{minipage}[b]{0.49\textwidth}
        \centering
        \scriptsize
        \begin{tabularx}{\linewidth}{
    L{1.5cm}
    Y
    C{1.3cm}
    C{1.6cm}
}
    \textbf{Model} & \textbf{Dataset} & \textbf{RMS diff.} & \textbf{RMS max diff.} \\
\toprule
    \multirow{3}{*}{Olmo-3-7B} & EQ & 4.4\% & 14.5\% \\
     & SQA & 2.2\% & 6.0\% \\
     & IKP & 6.5\% & 21.2\% \\
\addlinespace
    \multirow{3}{*}{SmolLM-3-3B} & EQ & 7.3\% & 19.5\% \\
     & SQA & 2.9\% & 7.4\% \\
     & IKP & 10.9\% & 28.3\% \\
\addlinespace
    \multirow{3}{*}{K2-Horizon-7B} & EQ & 4.1\% & 10.3\% \\
     & SQA & 1.7\% & 4.6\% \\
     & IKP & 6.7\% & 17.3\% \\
\end{tabularx}

        \captionof{table}{\textbf{Fact recall fluctuations.} We report the RMS difference and the RMS max difference across adjacent checkpoints.}
        \label{tab:fact_fluctuations}
    \end{minipage}%
    \hfill
    \begin{minipage}[b]{0.49\textwidth}
        \centering
        \includegraphics[width=\linewidth]{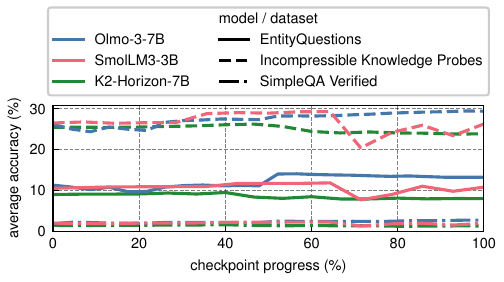}    
        \captionof{figure}{\textbf{Aggregate factual accuracy trends.}
        Fact recall is stable throughout post-training.
        }
        \label{fig:model_dataset_accuracy_trend}
    \end{minipage}%
\end{figure}

Factual recall fluctuates substantially during post-training, registering, e.g., an RMS (root-mean-square) difference between adjacent checkpoints of \(7.3\)\% for SmolLM3-3B in EntityQuestions, and $6.7$\% for K2-Horizon-7B in IKP (see~\cref{tab:fact_fluctuations}).
Moreover, we find that the RMS max diff., i.e., the root mean of the maximum squared difference across adjacent checkpoints, can reach \(21.2\)\% for Olmo-3-7B and \(28.3\)\% for SmolLM3-3B.
Aggregate factual recall accuracies, instead, are rather steady during post-training (\cref{fig:model_dataset_accuracy_trend}), with the only noticeable decrease in K2-Horizon-7B after switching from RL to SFT training (i.e., at \(40\)\% checkpoint progress in \cref{fig:model_dataset_accuracy_trend}).
These fluctuations reveal an interesting aspect of model behavior that prior work has largely overlooked.

\subsection{Data exposure}
\label{subsec:3.3_data_exposure}
A compelling explanation for the fluctuations is the post-training data exposure to the tested facts. 
To check this hypothesis, we exploit the template-based structure of EntityQuestions~\cite{sciavolino2021simple}, extracting triplets (\textcolor{RoyalBlue}{\textit{subject}}-\textcolor{JungleGreen}{\textit{object}}-\textcolor{OrangeRed}{\textit{relation}} -- e.g., \textcolor{JungleGreen}{Paris} is the \textcolor{OrangeRed}{capital of} \textcolor{RoyalBlue}{France}) composing the tested facts, and check whether they appear in the training data. 
Further details are in~\cref{subsec_appx:train_data_contamination_details}.

We applied this procedure to the post-training data of the three models, counting $\approx\!\!2.5$M, $\approx\!\!8.6$M, and $\approx\!\!8.6$M entries, respectively.
We found only $0.5\%$ of the evaluated facts from EntityQuestions in the post-training data of Olmo-3-7B, $2.5\%$ in that of SmolLM3-3B, and \(0\) in K2-Horizon-7B's.
In the first two cases, most leaks (e.g., $4/5$ in Olmo data) were found in the SFT split, accounting for the first half of checkpoints for Olmo-3-7B in \cref{fig:knowledge_fluctuations} and a single column for SmolLM3.
\textbf{This suggests that per-fact fluctuations \textit{cannot be explained} by simple training dataset contamination.}

To further support this thesis, we push this paradigm to the extreme: fine-tuning the model on data \textit{completely unrelated} to the evaluation sets. 
Specifically, we fine-tune Olmo-3-7B-Base~\citep{olmo2025olmo}, and Qwen3.5-9B-Base\footnote{Since intermediate checkpoints are unavailable, we report results on Qwen3.5 where possible.}~\citep{yang2025qwen3} on the math subset of Dolci-Think-RL-7B~\citep{olmo2025olmo} (training details in~\cref{subsec_appx:training_details}).
While we would expect that forgetting emerges for all concepts, results in \cref{tab:fact_fluctuation_after_dolci} show that fact recall improves for numerous facts and worsens by a proportional amount (e.g., $27.4$ vs.\ $14.9$ in EntityQuestions). These counter-intuitive results show that facts might \textit{re-emerge} even when fine-tuning on out-of-domain data, thus confirming that fluctuations in fact recall are not caused by training data contamination.

\subsection{Are fluctuations only caused by sampling?}
\label{subsec:3.4_are_fluctuations_caused_by_sampling}
If data is not the primary cause of fluctuations, we analyze whether they are %
caused by sampling variance.
To achieve this,  %
we compare the observed fluctuations (RMS) with those modeled by a stationary binomial distribution, i.e., assuming that sampling probabilities do not change.
Therefore, for a given model and dataset, we fit a binomial distribution over the observed trajectory via MLE, and simulate post-training trajectories by sampling from it (further details in~\cref{subsec_appx:hypothesis_testing}).

\Cref{tab:fact_fluctuation_binomial_null} compares the observed fluctuations with those modeled by the binomial distribution at $k=128$ rollouts, revealing that the RMS diff.\ of the observed trajectory is around $2$ times that of simulated trajectories, where the smallest difference is registered from K2-Horizon-7B checkpoints on SQA ($1.72$\% vs.\ $1.36$\%), and the largest from SmolLM3-3B on IKP ($10.9$\% vs.\ $3.06$\%).
Under $10$k simulated trajectories, all nine comparisons show statistically significant differences, with the minimum admitted $p$-value of $9\times10^{-4}$, rejecting the hypothesis that sampling alone causes fluctuations.
Thus, \textbf{sampling probabilities \textit{are} the element that fluctuates during post-training.}

\begin{figure}[tp]
    \begin{minipage}[b]{0.48\textwidth}
    \vspace{0pt}
        \centering
        \scriptsize
        \begin{tabularx}{\linewidth}{
    L{1.3cm}
    Y
    Y
    Y
}
    \textbf{Model} & \textbf{Dataset} & \textbf{Improved} & \textbf{Worsened} \\
\toprule
    \multirow{3}{*}{Olmo-3-7B} & EQ & 8.4 & 17.5 \\
     & IKP & 25.3 & 26.7 \\
     & SQA & 10.5 & 10.9 \\
\addlinespace
    \multirow{3}{*}{Qwen3.5-9B} & EQ & 27.4 & 14.9 \\
     & SQA & 24.3 & 15.9 \\
     & IKP & 39.1 & 36.7 \\
\end{tabularx}

        \captionof{table}{\textbf{Percentage of facts with changed recall after math SFT.} Facts improve and worsen despite not being in the training set.
    }
    \label{tab:fact_fluctuation_after_dolci}
    \end{minipage}%
    \hfill
    \begin{minipage}[b]{0.48\textwidth}
        \vspace{0pt}
        \centering
        \scriptsize
        \begin{tabularx}{\linewidth}{L{1.2cm} YYYYY}
    \textbf{Model} & \textbf{Dataset} & \makecell{\textbf{Obs.}\\\textbf{RMS}} & \makecell{\textbf{Sim.}\\\textbf{RMS}} & $p_{\text{adj}}$ & \textbf{Sig.}\ \\
\toprule
    \multirow{3}{*}{Olmo-3-7B} & EQ & 4.44\% & 2.19\% & 0.0009 & \checkmarkcell \\
     & SQA & 2.20\% & 1.59\% & 0.0009 & \checkmarkcell \\
     & IKP & 6.52\% & 3.06\% & 0.0009 & \checkmarkcell \\
\addlinespace
    \multirow{3}{*}{SmolLM3-3B} & EQ & 7.32\% & 2.33\% & 0.0009 & \checkmarkcell \\
     & SQA & 2.94\% & 1.57\% & 0.0009 & \checkmarkcell \\
     & IKP & 10.9\% & 3.06\% & 0.0009 & \checkmarkcell \\
\addlinespace
    \multirow{3}{*}{K2-Horizon-7B} & EQ & 4.14\% & 2.01\% & 0.0009 & \checkmarkcell \\
     & SQA & 1.72\% & 1.36\% & 0.0009 & \checkmarkcell \\
     & IKP & 6.69\% & 3.11\% & 0.0009 & \checkmarkcell \\
\end{tabularx}

        \captionof{table}{\textbf{Observed fluctuations vs.\ fluctuations under the stationary-binomial null.}}
        \label{tab:fact_fluctuation_binomial_null}
    \end{minipage}%
\end{figure}

\section{Delving deeper into sampling variance: how is forgetting overestimated?}
\label{sec:4_sampling_variance}
This section analyzes the consequences of sampling variance on fact recall. We show that facts can appear to be forgotten and subsequently reappear under existing metrics (\cref{subsec:4.1_forgotten_and_recquired_facts}), that sampling stochasticity partly explains these events (\cref{subsec:4.2_is_sampling_stochasticity_the_source_of_forgetting}), and that this can lead to overestimating forgetting (\cref{subsec:4.3_apparent_forgetting}).

\subsection{Forgotten and reacquired facts}
\label{subsec:4.1_forgotten_and_recquired_facts}
\begin{figure}[tp]
    \centering
    \includegraphics[width=\linewidth]{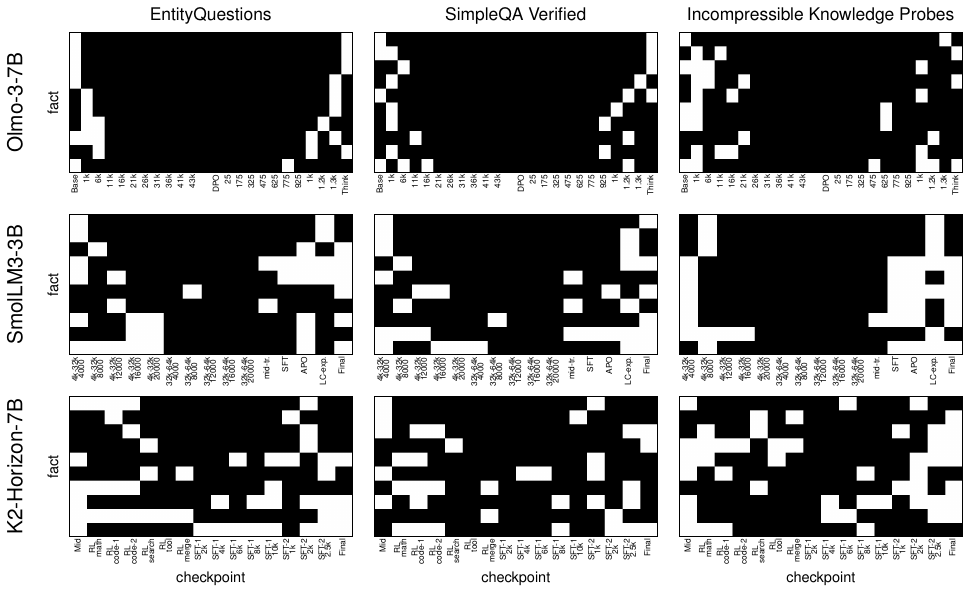}
    \caption{\textbf{Facts with the longest oblivion times.} Trajectories of the top-$10$ facts with the longest oblivion time, i.e., the time between when a fact appears forgotten and then reacquired. Facts can appear to be forgotten (in black) during post-training, to then reappear (in white) at the end.
    }
    \label{fig:top_oblivion_facts_heatmap}
\end{figure}

We start by intuitively showing why sampling variance leads to overestimating forgetting.
We follow the experimental procedure in~\cref{subsec:3.2_is_fact_recall_stable}
considering a fact as ``forgotten'' if it is never generated at least once in 128 rollouts.
By this definition, facts can be forgotten and reacquired multiple times during training. 
\Cref{fig:top_oblivion_facts_heatmap} shows a few extreme cases.
For each model--dataset pair, we report the top-$10$ facts by oblivion time, the longest period in which a fact was not extracted in 128 rollouts.
Some facts ``disappear'' through post-training and ``reappear'' only after millions of training samples.
We report a few qualitative examples in~\cref{sec_appx:qualitative_examples}.
Although this may suggest fluctuations in sampling probabilities, the next subsection shows that sampling variance explains a large share of these events.

\subsection{Is sampling stochasticity the source of forgetting?}
\label{subsec:4.2_is_sampling_stochasticity_the_source_of_forgetting}
We now measure how much forgetting and reappearance is caused by sampling stochasticity, by comparing them with rollouts simulated from a binomial distribution (\cref{subsec:3.4_are_fluctuations_caused_by_sampling}).
\cref{tab:fact_disappearance_reappearance_null} compares the observed and simulated percentage of facts that are forgotten and reappear (f\&r) at least once during the post-training trajectory at $k=128$ rollouts (\cref{subsec_appx:stationary_null_at_different_budgets} extends these results to lower rollout budgets).
Although the differences between the observed and simulated f\&r rates are statistically significant in four of the nine cases (i.e., all Olmo-3-7B evaluations and SmolLM3-3B in EQ), sampling alone accounts for a large share of f\&r events, while the share due to real changes in recall probability varies across models (\cref{tab:fr_split_half_within_stage}).
For instance, the percentage of facts that appear to be forgotten and then reappear from Olmo-3-7B in IKP is $46.3$\% against $41.4$\% in the simulated case.
Moreover, the observed f\&r from SmolLM3-3B in SimpleQA Verified and all those of K2-Horizon-7B are lower than what simulations predict (e.g., \(22.6\)\% vs.\ \(26.0\)\% of K2-Horizon-7B in SimpleQA Verified).
\begin{wraptable}[13]{r}{0.5\linewidth}
    \centering
    \scriptsize
    \vspace{-\baselineskip}
    \begin{tabularx}{\linewidth}{L{1.2cm} YYYYY}
    \textbf{Model} & \textbf{Dataset} & \makecell{\textbf{Obs.}\\\textbf{f\&r}} & \makecell{\textbf{Sim.}\\\textbf{f\&r}} & $p_{\text{adj}}$ & \textbf{Sig.} \\
\toprule
    \multirow{3}{*}{Olmo-3-7B} & EQ & 30.9\% & 27.1\% & 0.0009 & \checkmarkcell \\
     & SQA & 35.6\% & 33.1\% & 0.0009 & \checkmarkcell \\
     & IKP & 46.3\% & 41.4\% & 0.0009 & \checkmarkcell \\
\addlinespace
    \multirow{3}{*}{SmolLM3-3B} & EQ & 23.2\% & 21.3\% & 0.004 & \checkmarkcell \\
     & SQA & 24.1\% & 26.5\% & 1.000 & \crossmarkcell \\
     & IKP & 35.6\% & 35.3\% & 1.000 & \crossmarkcell \\
\addlinespace
    \multirow{3}{*}{K2-Horizon-7B} & EQ & 15.8\% & 16.0\% & 1.000 & \crossmarkcell \\
     & SQA & 22.6\% & 26.0\% & 1.000 & \crossmarkcell \\
     & IKP & 27.2\% & 33.9\% & 1.000 & \crossmarkcell \\
\end{tabularx}

    \caption{\textbf{Observed f\&r events vs.\ f\&r events under the stationary-binomial null.}}
    \label{tab:fact_disappearance_reappearance_null}
\end{wraptable}
\add{Testing each f\&r event individually leads to the same conclusion. 
Under Benjamini--Hochberg correction, only $43$ of the $6{,}633$ events ($0.65$\%) show a significant drop in recall probability, and $96.5$\% of events cannot reach significance regardless of the correction, as a fact recalled $1$--$4$ times out of $128$ is statistically indistinguishable from one never recalled (see \cref{subsec_appx:per_event_fr_tests})}.
These results show that, even though recall probabilities may change during training, \textbf{f\&r events across checkpoints are an unreliable signal of real changes in recall probability, as a large share of them can be explained by finite-sampling stochasticity.}

\subsection{Apparent forgetting}
\label{subsec:4.3_apparent_forgetting}
We now illustrate the practical implications of interpreting forgetting as a binary (i.e., forgotten vs.\ recalled) event.
For each fact, we collect \(1024\) rollouts from the base and post-trained models.
We consider base model budget, i.e., number of rollouts, \(\budget_b \in \{1,2,\ldots,512\}\) and post-trained budget \(\budget_p \in \{\budget_b,2\budget_b,\ldots,1024\}\).
For each rollout budget \(\budget_b = \budget_p\), we estimate forgotten facts as those never recalled by the post-trained model but recalled at least once by the base model~\citep{harmon2025mapping}.
We refer to this as binary forgetting.
We then scale \(\budget_p\) and measure the average fraction of overturned decisions at each budget multiplier.\footnote{Because the maximum available budget is \(1024\), fewer initial budgets contribute at larger multipliers.}

\begin{figure}
    \centering
    \includegraphics[width=\linewidth]{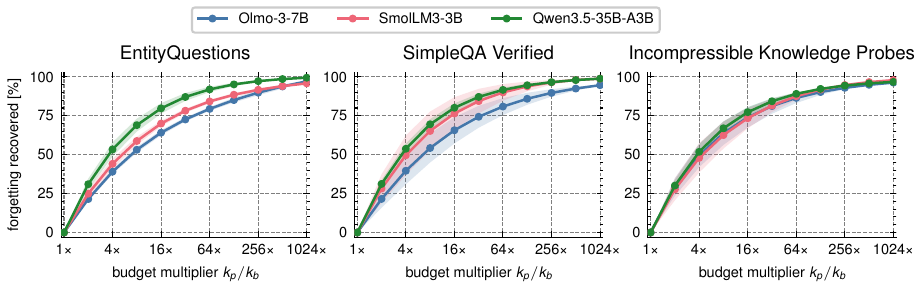}
    \caption{\textbf{Additional sampling overturns a large fraction of apparent forgetting.} For each multiplier \(\budget_p/\budget_b\), we show the mean fraction of overturned decisions across all initial budgets.}
    \label{fig:knowledge_recovery_scaling_forgetting_recovery}
\end{figure}
\Cref{fig:knowledge_recovery_scaling_forgetting_recovery} shows this analysis for Olmo-3-7B, SmolLM3-3B, and Qwen3.5-35B-A3B. 
Across model--dataset pairs, doubling and quadrupling the post-training budget overturn, on average, \(27.3\)\% and \(47.7\)\% of forgetting decisions, respectively.
The strongest recovery occurs for Qwen3.5-35B-A3B on SimpleQA Verified, where doubling and quadrupling recover \(31.2\)\% and \(53.8\)\%, respectively.
Under the largest budget imbalance (\(\budget_b=1\), \(\budget_p=1024\)), additional sampling overturns the decision for \(94.7\)--\(99.5\)\% of facts initially labeled as forgotten across the nine model--dataset pairs.
\add{\Cref{subsec_appx:effect_thinking_in_forgetting} extends these results comparing think-off vs.\ think-on variants of models.}

Thus, a change in forgetting classification shows that these \textbf{binary labels depend \textit{strongly} on the rollout budget, and do not establish a change in recall probabilities,} since additional samples may produce a correct answer by chance even when recall probability is unchanged.

\section{Certified knowledge loss}
\label{sec:5_certified_removal}
{Sampling variance can lead to overestimating forgetting, but reducing the former requires increasing the number of rollouts. We instead formalize a certified lower bound on knowledge loss for a given estimation budget, demonstrating that it does not overestimate forgetting, even with few rollouts (\cref{subsec:5.1_metric_definition}). We then show how it tightens as the number of rollouts increases, use our metric to quantify facts forgotten by the tested models, and compare \(\Delta\tilde\knowledge\) with binary forgetting (\cref{subsec:5.2_results}).}

\begin{figure}
    \centering
    \begin{subfigure}{0.33\linewidth}
        \centering
        \includegraphics[width=\linewidth]{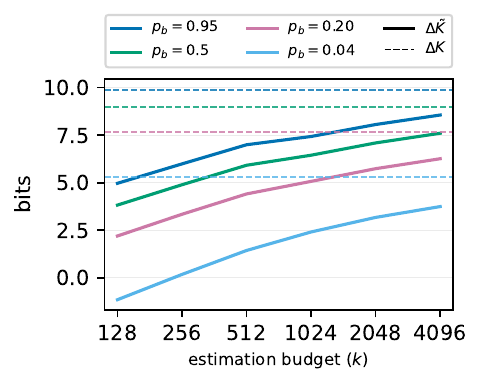}
        \caption{}
        \label{fig:bound_tightness}
    \end{subfigure}%
    \begin{subfigure}{0.33\linewidth}
        \centering
        \includegraphics[width=\linewidth]{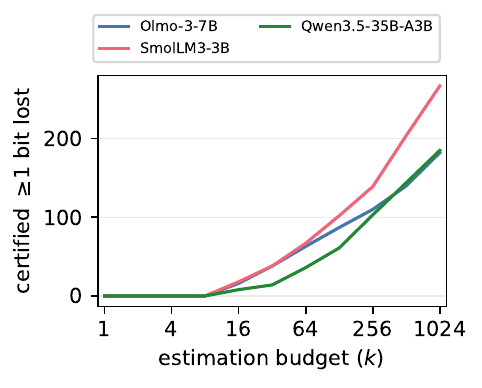}
        \caption{}
        \label{fig:certified_forgotten_facts}
    \end{subfigure}%
    \begin{subfigure}{0.33\linewidth}
        \centering
        \includegraphics[width=\linewidth]{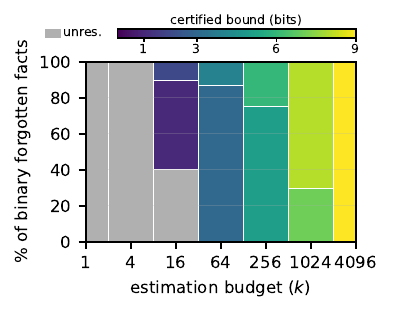}
        \caption{}
        \label{fig:bound_yield}
    \end{subfigure}%
    \caption{
    (a) \textbf{Bound tightness.} We show the tightness of the knowledge loss lower bound at fixed post-trained probability (\(p_p=10^{-3}\)), and different estimation budgets \(k\) and base model probabilities (\(p_b\)). Dotted lines represent the true value \(\Delta\knowledge\).
    (b) \textbf{Total number of forgotten facts,} among those tested, for which \(\Delta\tilde\knowledge \ge 1\) bit.
    (c) \(\mathbf{\Delta\tilde\knowledge}\)\textbf{ vs.\ binary forgetting.} Bits certified by \(\Delta\tilde\knowledge\) for facts classified as forgotten under the binary forgetting criterion, with \(p_b=0.5\), \(p_p=10^{-3}\), and \(\Delta\knowledge\approx9\) bits.
    }
    \label{fig:placeholder}
\end{figure}

\subsection{Metric definition}
\label{subsec:5.1_metric_definition}
Let us redefine the factual knowledge 
about \(\fact\) elicited by \(\query\) as the reduction in correct-answer surprisal, measured in bits, relative to a reference probability as:
\begin{equation}
    \label{eq:knowledge_definition}
    \knowledge_\checkpoint(\fact, \query) \;\coloneq\; \log_2\frac{p_\checkpoint(\fact, \query)}{\pi(\fact, \query)},
\end{equation}
where \(\pi(\fact,\query)\) is the probability of sampling the correct answer from the uniform distribution of valid answers.
Let \(\theta_b\) and \(\theta_p\) be the weights of the base and post-trained model, respectively.
From~\cref{eq:knowledge_definition}, we can measure the knowledge difference, in bits, on the same fact between the two as:
\begin{equation}
    \label{eq:delta_knowledge}
    \Delta\knowledge \;=\; \knowledge_{\checkpoint_b} - \knowledge_{\checkpoint_p} \;=\; \log_2 \frac{p_b(\fact, \query)}{p_p(\fact, \query)},
\end{equation}
with $p_b$ and $p_p$ the base and post-trained model probabilities. %
Estimating $p_b$ and $p_p$ with low variance %
requires a prohibitive number of rollouts, especially for facts hard to recall.
Instead of estimating it, %
we derive a lower bound $\Delta\tilde{\knowledge}$ on the loss at a resolution of $\bits$ bits, measuring knowledge loss as: %
\begin{equation}
    \label{eq:certified_loss}
    \Delta\tilde{\knowledge} \;\coloneq\; \log_2\frac{l_b(\fact, \query)}{u_p(\fact, \query)},
\end{equation}
where $l_b$ and $u_p$ are the lower and upper bounds of the base and post-trained model, estimated via the Clopper--Pearson bound~\citep{clopper1934use} with budget $\budget_b$ and \(\budget_p\), and error rate $\alpha$.

\begin{proposition}
\label{prop:certified}
Let $l_b$ and $u_p$ be one-sided Clopper--Pearson bounds at level $\alpha/2$ computed from $k_b$ and $k_p$ rollouts. 
Then \(\Delta\tilde{K}\le\Delta K\), with probability at least $1-\alpha$.
Moreover, if the post-trained model produces zero correct rollouts out of budget
\begin{equation}
  k_p^{b} \;=\; \left\lceil
    \frac{\ln(\alpha/2)}{\ln\!\left(1 - \tfrac{l_b}{2^{b}}\right)}
  \right\rceil ,
  \label{eq:budget}
\end{equation}
then $\Delta\tilde{K} \ge b$; that is, at least $b$ bits of knowledge loss are certified at level $\alpha$.
\end{proposition}
\begin{proof}
    Proof in \cref{subsec_appx:lower_bound_knowledge_diff}.
\end{proof}

\subsection{Results}
\label{subsec:5.2_results}

\paragraph{Bound tightness.}
\Cref{fig:bound_tightness} shows how \(\Delta\tilde\knowledge\) varies w.r.t.\ the true value (\(\Delta\knowledge\)) as the estimation budget increases at different base model probabilities (\(p_b\)) and with fixed post-trained probability \(p_p=10^{-3}\).
{Because variance is too high} at low budgets, \(\Delta\tilde\knowledge\) certifies a knowledge loss about \(5\) bits lower than the true value when $p_b \ge 0.20$.
Yet, the returned value still represents a large loss in recall probability (e.g., $4$ bits lost imply \(16\times\) less likelihood of recalling the correct answer).
As the rollout budget approaches \(2^{11}\)--\(2^{12}\), the variance decreases, the bounds tighten, and the estimated knowledge loss approaches its true value.
\Cref{subsec_appx:budget_allocation} extends this analysis, investigating how separate rollout budgets (\(\budget_b\) and \(\budget_p\)) affect the estimate, finding that scaling \(\budget_p\) is more beneficial.

\begin{table}[tp]
    \centering
    \scriptsize
    \begin{tabularx}{\linewidth}{
        L{1.6cm}
        C{1cm}
        *{12}{Y}
        }
         &  & \multicolumn{3}{c}{$m=1$} & \multicolumn{3}{c}{$m=2$} & \multicolumn{3}{c}{$m=3$} & \multicolumn{3}{c}{$m=4$} \\
    \cmidrule(lr){3-5}\cmidrule(lr){6-8}\cmidrule(lr){9-11}\cmidrule(lr){12-14}
        \textbf{Model} & \textbf{Dataset} & \textbf{Cert.} & \textbf{Contr.} & \textbf{Unres.} & \textbf{Cert.} & \textbf{Contr.} & \textbf{Unres.} & \textbf{Cert.} & \textbf{Contr.} & \textbf{Unres.} & \textbf{Cert.} & \textbf{Contr.} & \textbf{Unres.} \\
    \toprule
        \multirow{3}{*}{Olmo-3-7B} & EQ & 95.9 & 0.9 & 3.3 & 98.2 & 0.0 & 1.8 & 99.0 & 0.0 & 1.0 & 99.0 & 0.0 & 1.0 \\
         & SQA & 94.7 & 0.0 & 5.3 & 98.5 & 0.0 & 1.5 & 99.1 & 0.0 & 0.9 & 99.0 & 0.0 & 1.0 \\
         & IKP & 92.7 & 1.1 & 6.2 & 96.3 & 0.4 & 3.3 & 97.5 & 0.3 & 2.3 & 98.0 & 0.3 & 1.7 \\
    \addlinespace
        \multirow{3}{*}{SmolLM3-3B} & EQ & 69.8 & 10.4 & 19.8 & 85.0 & 1.9 & 13.1 & 90.2 & 0.0 & 9.8 & 93.3 & 0.0 & 6.7 \\
         & SQA & 60.0 & 4.0 & 36.0 & 90.9 & 0.0 & 9.1 & 100.0 & 0.0 & 0.0 & 100.0 & 0.0 & 0.0 \\
         & IKP & 57.2 & 24.0 & 18.8 & 77.5 & 6.0 & 16.6 & 78.7 & 5.3 & 16.0 & 92.3 & 0.0 & 7.7 \\
    \addlinespace
        \multirow{3}{*}{K2-Horizon-7B} & EQ & 65.3 & 4.2 & 30.6 & 81.2 & 0.0 & 18.8 & 94.4 & 0.0 & 5.6 & 90.9 & 0.0 & 9.1 \\
         & SQA & 87.5 & 0.0 & 12.5 & 100.0 & 0.0 & 0.0 & 100.0 & 0.0 & 0.0 & 100.0 & 0.0 & 0.0 \\
         & IKP & 65.0 & 8.6 & 26.4 & 87.5 & 1.6 & 10.9 & 94.4 & 2.8 & 2.8 & 100.0 & 0.0 & 0.0 \\
    \end{tabularx}
    \caption{\textbf{Persistence of certified knowledge loss.} We certify a loss \(\ge\!1\) bit relative to the base model at every checkpoint in a window of \(m\) checkpoints. We pool up to three later checkpoints and report the percentage of certified events whose loss is again \textit{certified}, \textit{contradicted}, or \textit{unresolved}.}
    \label{tab:window}
\end{table}

\paragraph{Number of estimated forgotten facts.}
\Cref{fig:certified_forgotten_facts} shows the number of facts for which our metric certifies a loss from the base model of at least \(1\) bit on the three datasets.
Using fewer than \(16\) rollouts, {our metric cannot confidently} certify any loss, as uncertainty is too high. %
By increasing the budget \(\budget\) over this value, we see a monotonic increase in the number of samples losing at least \(1\) bit of information, i.e., \(182\), \(267\), and \(185\) facts at a budget of $1024$ rollouts for Olmo-3-7B, SmolLM3-3B, and Qwen3.5-35B-A3B.
In \cref{sec_appx:qualitative_examples}, we report facts that lose most bits after post-training. %
\begin{wrapfigure}[17]{r}{0.5\linewidth}
    \vspace{-\baselineskip}
    \centering
    \includegraphics[width=\linewidth]{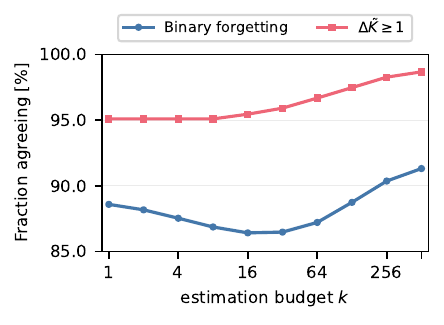}
    \caption{\textbf{Metric consistency.} Percentage of consistent predictions (forgotten/recalled) for two separate estimates at different rollouts \(\budget\) averaged over all models and datasets.}
    \label{fig:forgetting_consistency}
\end{wrapfigure}

However, computing \(\Delta\tilde\knowledge\) between two checkpoints remains subject to fluctuations in sampling probabilities.
\Cref{tab:window} shows that a loss of at least one bit certified at a single checkpoint can be contradicted or become unresolvable at subsequent checkpoints (\(m=1\)).
For instance, only \(57.2\%\) of IKP facts marked as forgotten by at least one bit in SmolLM3-3B are confirmed by subsequent checkpoints.
Requiring the previous \(m-1\) checkpoints to also certify a loss of at least one bit reduces the effect of these fluctuations. 
Confirmation then rises to \(77.5\%\) for \(m=2\) and \(92.3\%\) for \(m=4\), in the previous example.
{Therefore, \(\mathbf{\Delta\tilde\knowledge}\) \textbf{can be extended to account for fluctuations}, provided that intermediate checkpoints are available.}
Full experimental details are in \cref{subsec_appx:accounting_for_fluctuations}.

\paragraph{Comparison with binary forgetting.}
{We now compare our metric with binary forgetting.}
Given simulated facts that the base model recalls at least once and that are never recalled by the final model, \Cref{fig:bound_yield} shows the corresponding certified knowledge loss \(\Delta\tilde\knowledge\) at varying budget \(\budget\).
Although the binary metric flags facts as forgotten even at low budgets, \(\Delta\tilde\knowledge\) leaves them unresolved until \(\budget = 8\), where a small fraction of samples have certified knowledge loss greater than \(0\) bits.
As we increase the rollout budget to \(64\), all facts are marked as forgotten by at least \(2\) bits, and further increasing the budget better approximates the true loss \(\Delta\knowledge\approx9\).

In~\cref{fig:forgetting_consistency}, we study the prediction consistency (forgotten/recalled) of the two metrics for two separate estimates at budget \(\budget\), averaged across each model--dataset pair. %
\(\mathbf{\Delta\tilde\knowledge}\) \textbf{achieves more consistent agreement} {between the two estimates} than binary forgetting, showcasing its higher reliability (full experiment in~\cref{subsec_appx:metric_consistency}).

Finally, it is worth noting that while binary forgetting tends to $0$ as \(\budget\rightarrow+\infty\) when \(p_p>0\), \(\Delta\tilde\knowledge\rightarrow\Delta\knowledge\) as \(\budget\rightarrow+\infty\).
This means that while binary forgetting marks fewer facts as forgotten as the rollout budget increases, limiting interpretation, \(\Delta\tilde\knowledge\) returns a conservative estimate of the bits lost, approaching the true value (\(\Delta\knowledge\)).
\add{\Cref{subsec_appx:extending_multifact_certification,subsec_appx:frontier_models} validate $\Delta\tilde\knowledge$ certification to multiple facts and scale results to a frontier model, respectively.}

\section{Conclusion}
In this work, we show that existing measures of factual knowledge forgetting can\circled{1}mask compensating gains and losses across facts during post-training,\circled{2}fail to account for transient sampling-probability changes, and\circled{3}overestimate forgetting by overlooking sampling variance.
We demonstrate\circled{1}--\circled{2}at intermediate post-training checkpoints, where correct-answer probabilities fluctuate as individual facts improve and worsen despite stable aggregate trajectories.
We demonstrate\circled{3}by showing that sampling alone can often explain a failure to recall a fact.
To address these limitations, we introduce a formal measure of forgotten knowledge based on a certified lower bound, in bits, on the log ratio of the base model’s sampling probability to that of the post-trained model.
For facts with no correct rollouts, this metric assigns low sampling probability rather than automatically labeling them forgotten.
Overall, failed recall under finite sampling does not directly imply catastrophic forgetting, and recall fluctuations should be accounted for when evaluating unlearning and safety methods.

\section*{Reproducibility statement}
All model checkpoints and datasets used are publicly released and available at the time of writing.
Construction and filtering of benchmarks are described in
\cref{subsec_appx:benchmarks_details}.
Answer sampling and judging are exhaustively described in \cref{subsec_appx:answer_extraction_details}, along with an estimate of the rollouts generated for this project, and the hardware and software used.
\Cref{subsec_appx:hypothesis_testing,subsec_appx:train_data_contamination_details,subsec_appx:training_details}, instead, report the experimental details for the data contamination analysis, fine-tuning on math data, and simulated rollouts via a binomial distribution.
Finally, we publicly release our code at \url{https://github.com/tdemin16/Measuring-Factual-Knowledge-Forgetting} to facilitate reproducibility.

\section*{Acknowledgements}
We acknowledge the CINECA award under the ISCRA initiative for the availability of high-performance computing resources and support. The authors gratefully acknowledge the scientific support and HPC resources provided by the Erlangen National High Performance Computing Center (NHR@FAU) of the Friedrich-Alexander-Universität Erlangen-Nürnberg (FAU) under the BayernKI project v115be. BayernKI funding is provided by Bavarian state authorities.
This work is supported by the EU projects ELIAS (No.01120237) and ELLIOT (101214398). Thomas De Min is funded by NextGeneration EU. We thank the Multimedia and Human Understanding Group (MHUG) and the Fundamental AI LAB (FunAI) for their valuable feedback and insightful suggestions.

\bibliography{references}
\bibliographystyle{iclr2027_conference}

\clearpage

\appendix
\crefalias{section}{appendix}
\crefalias{subsection}{appendix}
\crefalias{subsubsection}{appendix}

{
\LARGE 
\textsc{Appendix}
}

\startcontents
\printcontents{}{1}{\setcounter{tocdepth}{2}}

\clearpage

\section{Experimental details}
\label{sec_appx:experimental_details}
This section provides a detailed overview of the experimental procedure followed in the manuscript.
\Cref{subsec_appx:evaluated_checkpoints} lists which checkpoints we use to measure trajectory fluctuations.
\Cref{subsec_appx:benchmarks_details} details the benchmarks used for testing factual knowledge and their content.
Then, \cref{subsec_appx:answer_extraction_details} fully describes the pipeline we used to extract answers from existing LLM checkpoints.
While \cref{subsec_appx:train_data_contamination_details} provides the procedure followed for assessing data contamination analysis
\Cref{subsec_appx:training_details} reports the hyperparameters we used for fine-tuning base models on math data (see \cref{subsec:3.3_data_exposure}).
Finally, \cref{subsec_appx:hypothesis_testing} details how stationary binomial distributions can determine whether sampling variance explains fluctuations and f\&rs.

\subsection{Evaluated checkpoints}
\label{subsec_appx:evaluated_checkpoints}
In the manuscript, we measure factual recallability across post-training checkpoints for Olmo-3-7B~\citep{olmo2025olmo}, SmolLM3-3B~\citep{smollm3}, and K2-Horizon-7B~\citep{k2horizon2026}. 
We selected these models because their intermediate checkpoints are available for direct download from Hugging Face.
For experiments that do not require access to intermediate checkpoints, we also rely on the base version of Qwen3.5-9B~\citep{yang2025qwen3} and Qwen3.5-35B-A3B~\citep{yang2025qwen3} to compute forgetting.

For Olmo-3-7B, we evaluate the base model (Olmo-3-1025-7B), followed by $10$ intermediate checkpoints obtained through SFT on Dolci-Think-SFT~\citep{olmo2025olmo}, the Olmo-3-7B-Think-SFT and Olmo-3-7B-Think-DPO checkpoints, $10$ checkpoints obtained through RLVR~\citep{shao2024deepseekmath} on Dolci-Think-RL~\citep{olmo2025olmo}, and the final Olmo-3-7B-Think model, for a total of $24$ checkpoints.
Because SmolLM3-3B lacks fine-grained intermediate post-training checkpoints, we include several long-context extension checkpoints among the evaluated checkpoints. 
Specifically, we evaluate $5$ ``4k-to-32k'' and $5$ ``32k-to-64k'' long-context extension checkpoints, followed by the \emph{mid-training}, SFT, APO soup, \emph{long-context expert}, and final checkpoints (SmolLM3-3B)~\citep{smollm3}, for a total of $15$ checkpoints.
Finally, for K2-Horizon-7B~\citep{k2horizon2026}, we evaluate the final mid-training checkpoint, $6$ RL fine-tuning checkpoints, $8$ SFT checkpoints evenly split between the SFT 1 and SFT 2 pipelines, and the final model, for a total of $16$ checkpoints.

\subsection{Factual knowledge benchmarks}
\label{subsec_appx:benchmarks_details}
We sample facts from established benchmarks to probe model knowledge.
EntityQuestions is a template-based benchmark derived from Wikidata triplets and spanning $24$ distinct domains.
Following~\citet{gekhman2025inside,gekhman2026thinking}, we restrict our evaluation to $4$ challenging relations (i.e., P176, P264, P50, and P26), uniformly sampling $1$k facts in total.
SimpleQA Verified is a collection of realistic factual knowledge questions obtained by filtering noisy samples from SimpleQA~\citep{wei2024measuring}, resulting in $1$k queries.
Incompressible Knowledge Probes, in contrast, is a recently proposed set of $1.3$k incompressible factual knowledge queries used to extrapolate parameter counts from closed-weight models.

\subsection{Answer extraction details}
\label{subsec_appx:answer_extraction_details}
As described in the main manuscript, we probe LLMs’ extractable factual knowledge using closed-book QAs and sample multiple independent rollouts from each model’s output distribution.
We compare each generated response with the ground-truth answer to determine whether it contains the correct answer.

\paragraph{Input prompt.}
The input prompt format is largely consistent across base (i.e., models without a chat template) and post-training checkpoints (i.e., models with a chat template).
However, to prompt base models with factual knowledge questions, we construct a simple chat template designed to elicit concise answers from base LLMs:
{
\small
\begin{verbatim}
    Answer directly and concisely.\n
    Question: What is the capital of France?\n
    Answer:
\end{verbatim}
}
This instruction alone is insufficient to reliably elicit concise answers from base LLMs~\cite{brown2020language,min2022rethinking}; thus, we prepend \(3\) in-context exemplars sampled from different facts except the one being evaluated, yielding the following format:
{
\small
\begin{verbatim}
    Answer directly and concisely.\n
    Question: What is the capital of Australia?\n
    Answer: The capital of Australia is Canberra.
    Question: What is the capital of Italy?\n
    Answer: The capital of Italy is Rome.
    Question: What is the capital of Japan?\n
    Answer: The capital of Japan is Tokyo.
    Question: What is the capital of France?\n
    Answer:
\end{verbatim}
}
To ensure a fair comparison between base and post-trained models, we provide post-trained LLMs with the same three in-context exemplars, formatted as a multi-turn conversation.
For these models, the instruction ``{\smalltt{Answer directly and concisely}}'' is provided as the system prompt.

\paragraph{Rollout sampling.}
For each question, we sample \(128\) rollouts at every evaluated checkpoint unless otherwise specified. 
Following~\citet{gekhman2025inside}, we generate one rollout using greedy decoding\footnote{Although including one greedy rollout violates the i.i.d.\ assumption underlying our certification, its effect on the counts in \cref{fig:certified_forgotten_facts} is negligible. Excluding it changes the number of certified facts by at most four per model across all tested budgets and by at most one at the largest budget.} and the remaining rollouts using stochastic decoding with temperature \(1\), top-\(p\) \(1.0\), and top-\(k\) disabled.
We set all random seeds deterministically to improve reproducibility.
We allow models to generate up to approximately \(32\)k tokens.
Thinking is enabled for all models except SmolLM3-3B, for which we observed comparable results without it.
For K2-Horizon-7B, we set the thinking effort to \smalltt{lowest}, as higher effort levels consistently exhausted the token budget.
Generation proceeds in two stages. 
If a model does not produce a final answer within the initial token budget, we append an end-of-thinking tag, where applicable, followed by the prompt \smalltt{Final Answer:}, and allow the model to generate up to \(128\) additional tokens.
However, across the three post-trained models evaluated with \(1{,}024\) rollouts per fact, only a negligible fraction of rollouts reach this limit (\(0.45\%\) overall, with a maximum of \(2.06\%\) for Qwen3.5-35B-A3B on EQ).
Finally, we strip thinking from models in which it is enabled and judge only the final answer.

We use vLLM~\citep{kwon2023efficient} to generate multiple rollouts efficiently in parallel and Ray~\citep{moritz2018ray} to distribute the workload across multiple nodes equipped with NVIDIA A100 GPUs. 
To ensure reproducibility across machines, we run all experiments within an Apptainer container.

\paragraph{Judging correctness.}
We consider an answer correct if it exactly matches at least one of the valid ground-truth answers.
We use exact-match evaluation primarily because of its computational efficiency, since writing this paper required generating approximately \(100\) million rollouts.
Moreover, we observed a high false-positive rate when using LLM-based judges~\cite{fu2024gptscore,liu2023g,chandak2025answer} to evaluate long-form answers.
Exact match is particularly appropriate in our setting because the evaluated facts and their answers are typically drawn directly from the tested models' pretraining data.
Consequently, model outputs generally follow the format of the corresponding ground-truth answers, resulting in high precision.
Nonetheless, we quantify the false-negative rate introduced by the exact-match in~\cref{subsec_appx:exact_match_false_negatives}.

\subsection{Data contamination analysis}
\label{subsec_appx:train_data_contamination_details}
To compute the contamination analysis, we exploit the template-based structure of EntityQuestions, which allows us to extract the original Wikidata triplets, i.e., \textcolor{RoyalBlue}{\textit{subject}}-\textcolor{JungleGreen}{\textit{object}}-\textcolor{OrangeRed}{\textit{relation}}.
Triplets can be intuitively understood by considering the following example: ``Q: \smalltt{What is the \textcolor{OrangeRed}{capital of} \textcolor{RoyalBlue}{France}?} -- A: \smalltt{\textcolor{JungleGreen}{Paris}.}'' 
In the previous case, \textcolor{RoyalBlue}{France} is the \textit{subject}, \textcolor{JungleGreen}{Paris} is the \textit{object}, and \textcolor{OrangeRed}{capital of} is the \textit{relation}, which is conveyed through a static template that is fixed for all examples in the ``capital of'' domain.

We thus filtered out fact triplets that do not fluctuate during post-training, i.e., are monotonically decreasing triplets (i.e., facts that get worse over time) or remain stable (i.e., always/never recalled) throughout the trajectory.
Therefore, we preserve facts that either fluctuate or increase their recallability through post-training.

We then matched \textit{subjects} and \textit{objects} in the training data, excluding \textit{relations} as they are challenging to directly compare against.
To compute this match, we searched for the presence of the \textit{subject} in both the user query and the answer, for each training example.
If a match was found, we also searched for the \textit{object}, recording a positive match for the full fact if the \textit{object} was also found.

\begin{table}[tp]
    \centering
    \begin{tabular}{l c}
        \textbf{Hyperparameter} & \textbf{Value} \\
    \toprule
        learning rate & 10\(^{-5}\) \\
        weight decay & 0.01 \\
        scheduler & cosine \\
        learning rate warmup & 10\% \\
        optimizer & AdamW~\citep{loshchilov2017decoupled} \\
        loss & NLL on assistant-only output \\
        trainer & \smalltt{SFTTrainer} \\
        distributed strategy & FSDP \\
        precision & BF16 \\
        epochs & 3 \\
        batch size & 32 \\
        max.\ sequence length & 4096 \\
        gradient clipping & 1.0 \\
        seed & 42
    \end{tabular}
    \caption{Full list of training hyperparameters for the SFT experiment in \cref{subsec:3.3_data_exposure}.}
    \label{tab:sft_hyperparams}
\end{table}

\subsection{Training details}
\label{subsec_appx:training_details}
To further show that fluctuations in sampling probabilities are not induced by training data contamination, in \cref{subsec:3.3_data_exposure} we fine-tune base models with SFT on math data and show that fluctuations appear also in that case.
For this purpose, we focus on Qwen3.5-9B-Base and Olmo-3-1025-7B (base), and we fine-tune them on the math subset of Dolci-Think-RL-7B.
This subset contains multiple rollouts for each entry generated by Olmo-3-7B during the RL phase.
We keep one rollout for entries that have at least one correct solution, resulting in about $26$k examples, and train the above-mentioned base models for three epochs, resulting in about \(2.5\)k optimization steps.
The full list of hyperparameters is in~\cref{tab:sft_hyperparams}.

\subsection{Hypothesis testing}
\label{subsec_appx:hypothesis_testing}
In this section, we detail the procedure followed to test whether fluctuations and f\&r events are caused by sampling variance.
Let $\Pr\!\left[Y_{i,t}=1\mid X=\query_i;\, \checkpoint_t\right]$ denote the underlying probability that a rollout sampled from checkpoint $\checkpoint_t$ correctly answers query $\query_i$, where $Y_{i,t}\sim\operatorname{Bernoulli}(p_{i,t})$.
Then, if post-training dynamics do not affect the recall of fact $\query_i$, this probability should remain constant across checkpoints. We therefore consider the hypotheses:
\[
\begin{aligned}
    H_0 &: \forall\, i\in\left\{1,\ldots,\numfacts\right\}, \, p_{i,1}=p_{i,2}=\cdots=p_{i,\numcheckpoints},\\
    H_1 &: \exists\, i\in\left\{1,\ldots,\numfacts\right\}, \, \exists\, t,s\in\{1,\ldots,\numcheckpoints\},\, t\neq s, \text{ s.t. } p_{i,t}\neq p_{i,s},
\end{aligned}
\]
where $\numfacts$ and $\numcheckpoints$ are the number of evaluated facts and checkpoints, respectively.
Thus, $H_0$ states that the probability of correctly recalling fact $\query_i$ remains constant throughout post-training, whereas $H_1$ states that this probability changes at one or more checkpoints. 
We conduct the test at the significance level $\alpha=0.05$ and reject $H_0$ if the resulting $p$-value is less than that.

Since under the null hypothesis, the probability of sampling the correct answer for each fact is constant, we can model the sampling of $k$ independent rollouts as a binomial distribution.
However, since the probability of the correct answer $p_i$\footnote{Since probabilities are fixed throughout post-training, we can drop subscript $t$.} is latent, we estimate via MLE from real observations: $\hat{p}_i = \frac{\sum_t C_{i, t}}{kT}$, i.e., the fraction of correct counts over the total number of rollouts across the entire post-training.
Note that \(kT\) is about \(1920\)--\(3072\) in our experiments, depending on the model.

Using this estimate of $p_i$, we can approximate the distribution of the test statistic under $H_0$ using a parametric bootstrap.
For each simulation $b\in \left\{1, \ldots, B\right\}$, we independently sample  $\counts_{i,t}^{(b)}\sim\operatorname{Binomial}(k, \hat{p}_i)$, leading to simulated empirical recall probability $\hat{p}_{i,t}^{(b)}=\counts_{i,t}^{(b)} / k$.
Note that while simulation probabilities are fixed, recallability can vary across checkpoints because only a finite number of rollouts are observed.

\section{Knowledge loss lower bound}
\label{subsec_appx:lower_bound_knowledge_diff}
Let $X \sim \mathrm{Bin}(k, p)$ be the number of correct rollouts out of a budget $k$. 
The one-sided Clopper--Pearson bounds at error rate $\alpha/2$ are the corresponding Beta quantiles:
\begin{align}
  l(X; k, \alpha/2) &= B^{-1}\!\left(\tfrac{\alpha}{2}; \, X, \, k - X + 1\right),
  &&\text{with } l = 0 \text{ when } X = 0,
  \label{eq:cp-lower}\\[2pt]
  u(X; k, \alpha/2) &= B^{-1}\!\left(1 - \tfrac{\alpha}{2}; \, X + 1, \, k - X\right),
  &&\text{with } u = 1 \text{ when } X = k,
  \label{eq:cp-upper}
\end{align}
where $B^{-1}(\cdot\,; a, b)$ denotes the inverse CDF of the $\mathrm{Beta}(a,b)$ distribution. 
These are obtained by inverting the binomial tail probabilities and satisfy the coverage guarantee: for every $p \in [0,1]$,
\begin{equation}
  \Pr\!\left[\, l(X; k, \alpha/2) \le p \,\right] \ge 1 - \tfrac{\alpha}{2},
  \qquad
  \Pr\!\left[\, p \le u(X; k, \alpha/2) \,\right] \ge 1 - \tfrac{\alpha}{2}.
  \label{eq:cp-coverage}
\end{equation}
We write $l_b = l(X_b; k_b, \alpha/2)$ and $u_p = u(X_p; k_p, \alpha/2)$ for the bounds computed on the base and post-trained model, respectively.

Two consequences of \cref{eq:cp-upper} are used below. First, $u_p > 0$ for every
outcome: even at $X_p = 0$ the first shape parameter is $X_p + 1 > 0$, so the quantile is strictly positive. 
Second, at $X_p = 0$ the Beta$(1, k_p)$ CDF is $F(x) = 1 - (1-x)^{k_p}$, which inverts in closed form to
\begin{equation}
  u_p \big|_{X_p = 0} \;=\; 1 - \left(\tfrac{\alpha}{2}\right)^{1/k_p}.
  \label{eq:cp-zero}
\end{equation}

\begin{proof}[Proof of Proposition~\ref{prop:certified}]
    \paragraph{Certified lower bound.}
    Fix $(f,q)$ and write $p_b = p_b(f,q)$, $p_p = p_p(f,q)$. 
    Applying \cref{eq:cp-coverage} to each model separately and taking a union bound over the two failure events,
    \begin{equation*}
      \Pr\!\left[\, \{ l_b \le p_b \} \cap \{ p_p \le u_p \} \,\right]
      \;\ge\; 1 - \tfrac{\alpha}{2} - \tfrac{\alpha}{2}
      \;=\; 1 - \alpha,
    \end{equation*}
    which requires no independence between the two sets of rollouts. 
    It therefore suffices to show that the inequality holds deterministically on this event.
    
    Assume $p_p > 0$; otherwise $\Delta K = +\infty$ and the claim is trivial. 
    On the coverage event we have $0 \le l_b \le p_b$ and $0 < p_p \le u_p$, the latter being well defined since $u_p > 0$. From $p_p \le u_p$ we get $1/u_p \le 1/p_p$, and multiplying the two nonnegative inequalities termwise gives:
    \begin{equation*}
      \frac{l_b}{u_p} \;\le\; \frac{p_b}{u_p} \;\le\; \frac{p_b}{p_p}.
    \end{equation*}
    Since $\log_2$ is strictly increasing on $(0, \infty)$, the result follows immediately:
    \begin{equation*}
      \Delta\tilde{K} \;=\; \log_2 \frac{l_b}{u_p}
      \;\le\; \log_2 \frac{p_b}{p_p} \;=\; \Delta K ,
    \end{equation*}
    with the convention $\Delta\tilde{K} = -\infty$ when $l_b = 0$, for which the bound holds trivially.

    \paragraph{Certified budget.}
    Suppose that the post-trained model yields \(X_p = 0\) correct rollouts out of a budget $\budget_p$.
    In order to certify $\bits$ bits of knowledge loss then \(\Delta\tilde\knowledge\ge\bits\).
    For \(u_p > 0\):
    \begin{equation*}
        \log_2 \frac{l_b}{u_p} \ge b
        \iff \frac{l_b}{u_p} \ge 2^{b}
        \iff u_p \le \frac{l_b}{2^{b}}.
    \end{equation*}
    Substituting \cref{eq:cp-zero}, and rearranging:
    \begin{equation*}
        1 - \left(\tfrac{\alpha}{2}\right)^{1/k_p} \le \frac{l_b}{2^{b}}
      \iff
      \left(\tfrac{\alpha}{2}\right)^{1/k_p} \ge 1 - \frac{l_b}{2^{b}}.
    \end{equation*}
    Now, both sides are strictly positive for any \(\bits>0\) and \(l_b \le 1\), thus:
    \begin{equation*}
        \frac{1}{k_p}\ln\!\left(\tfrac{\alpha}{2}\right)
      \;\ge\; \ln\!\left(1 - \tfrac{l_b}{2^{b}}\right)
      \iff \frac{1}{k_p}
      \;\leq\; \frac{\ln\!\left(1 - \tfrac{l_b}{2^{b}}\right)}{\ln\!\left(\tfrac{\alpha}{2}\right)}
      \iff k_p \ge \frac{\ln\!\left(\tfrac{\alpha}{2}\right)}{\ln\!\left(1 - \tfrac{l_b}{2^{b}}\right)}.
    \end{equation*}
    Then, taking the smallest admissible integer leads to \cref{eq:budget}.
\end{proof}

\section{Additional results}
\label{sec_appx:additional_results}

\subsection{Exact-match--induced false negatives}
\label{subsec_appx:exact_match_false_negatives}
To evaluate \(100\) million rollouts efficiently, we use exact match, as described in \cref{subsec_appx:answer_extraction_details}. 
Although exact match can produce false negatives \citep{bulian2022tomayto}, we expect this issue to be marginal in our setting. 
To assess the amount of false negatives, we uniformly sampled \(1000\) model answers that exact match classified as incorrect and re-evaluated them using an LLM-as-judge \citep{fu2024gptscore,liu2023g,chandak2025answer}. 
Specifically, we used GPT-5.6 Luna \citep{openaimodels} and prompted it to determine whether each generated answer was semantically equivalent to its ground truth:
\begin{tcolorbox}
    Judge whether Answer should be accepted as semantically equivalent to GT. Compare meaning rather than exact wording, allowing harmless differences such as aliases, capitalization, formatting, and equivalent numeric forms. Use \smalltt{equivalent} only when Answer states the same answer as GT; use \smalltt{not\_equivalent} when it conflicts, differs materially, or does not provide the answer; use \smalltt{ambiguous} when equivalence cannot be determined reliably. Return only the JSON object required by the output schema.
\end{tcolorbox}
The judge identified \(3.4\%\) of the sampled answers as false negatives, while classifying none as ambiguous and the remaining \(96.6\%\) as true negatives. 
This result suggests that exact match introduces only a marginal number of false negatives in our setting and supports its use for our scenario.

\add{To further verify that exact match does not affect our main findings, we additionally audit three targeted pools of answers that exact match classified as incorrect, sampling \(1000\) answers from each of the following: (i) final-model answers to facts certified to have lost at least \(1\) bit at \(\budget=128\) (\cref{fig:certified_forgotten_facts}), (ii) answers at the zero-count checkpoints of f\&r events (\cref{subsec:4.1_forgotten_and_recquired_facts}), and (iii) final-model answers to the facts in \cref{tab:most_forgotten_facts}.
The judge marked \(13.1\%\), \(1.9\%\), and \(16.7\%\) of these answers false negatives, respectively.
These, however, are concentrated in a few facts rather than spread across the data, e.g., \(154\) of the \(188\) sampled forgotten facts (\(82\%\)) contain no false negatives.
Similarly, in \cref{tab:most_forgotten_facts}, false negatives are systematic in only three of the \(27\) audited rows (ranks \(1\) and \(2\) of Olmo-3-7B and rank \(2\) of SmolLM3-3B, all in IKP), while the remaining rows contain at most one flagged answer.}

\begin{wraptable}[8]{r}{0.65\linewidth}
    \centering
    \scriptsize
    \vspace{-\baselineskip}
    \setlength{\tabcolsep}{3pt}
    \begin{tabularx}{\linewidth}{l *{5}{Y}}
        & & & \multicolumn{3}{c}{\(\budget=1024\)} \\
        \cmidrule(lr){4-6}
        \textbf{Model} & \(\budget=128\) & \(\budget=1024\) & \textbf{EQ} & \textbf{SQA} & \textbf{IKP} \\
        \toprule
        Olmo-3-7B & 87$\to$66 & 182$\to$157 & 52$\to$44 & 46$\to$46 & 84$\to$67 \\
        SmolLM3-3B & 102$\to$87 & 267$\to$251 & 63$\to$60 & 32$\to$31 & 172$\to$160 \\
    \end{tabularx}
    \caption{\add{\textbf{Facts certified to have lost at least \(1\) bit, before \(\to\) after excluding facts with false negatives.}}}
    \label{tab:certified_false_negative_exclusion}
\end{wraptable}
To quantify the impact of these false negatives on \cref{fig:certified_forgotten_facts}, we conservatively exclude every fact with at least one answer judged equivalent, i.e., \(30\) and \(18\) of the \(3311\) facts for Olmo-3-7B and SmolLM3-3B, respectively, and recompute the number of certified facts.
\Cref{tab:certified_false_negative_exclusion} shows that the number of facts certified to have lost at least \(1\) bit remains substantial, decreasing from \(182\) to \(157\) for Olmo-3-7B and from \(267\) to \(251\) for SmolLM3-3B at \(\budget=1024\).
Moreover, our conclusions remain invariant, as no fact is certified below \(\budget=16\) and the count increases with the budget.
Thus, \textbf{exact-match false negatives can affect specific facts, but do not change our findings.}
Finally, we note that the LLM judge can also make mistakes, e.g., it accepts ``Adda de Kooning (divorced)'' as equivalent to ``Elaine de Kooning'', which makes the exclusion in \cref{tab:certified_false_negative_exclusion} conservative.

\begin{figure}
    \centering
    \includegraphics[width=\linewidth]{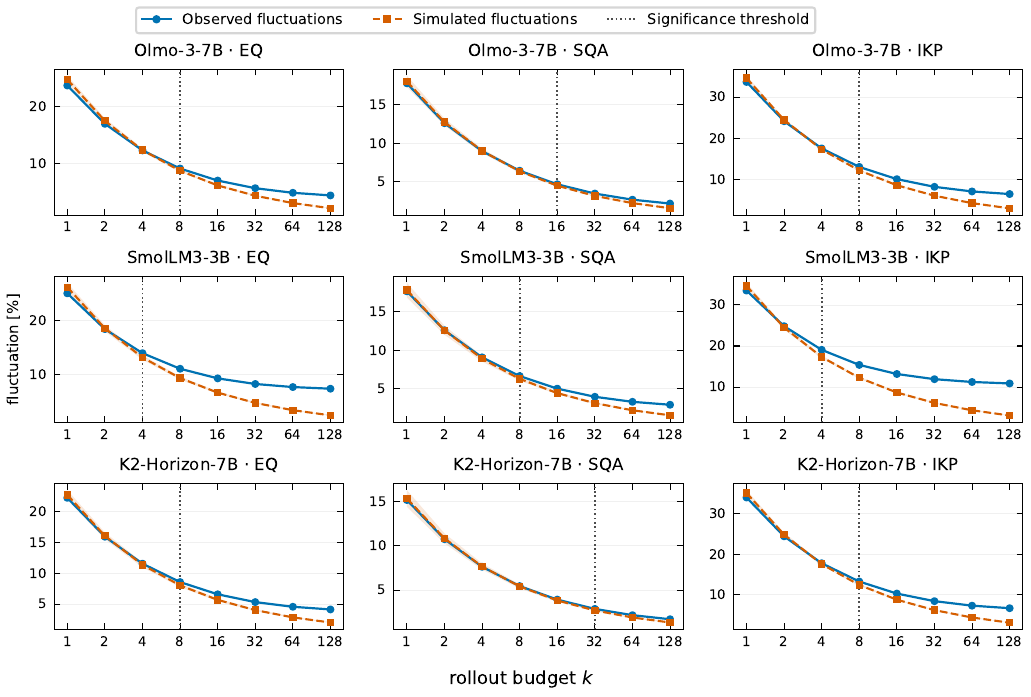}
    \caption{Observed fluctuations vs.\ fluctuations under the stationary-binomial null at different rollout budgets.}
    \label{fig:stationary_null_budget_adjacent_rms}
\end{figure}
\begin{figure}
    \centering
    \includegraphics[width=\linewidth]{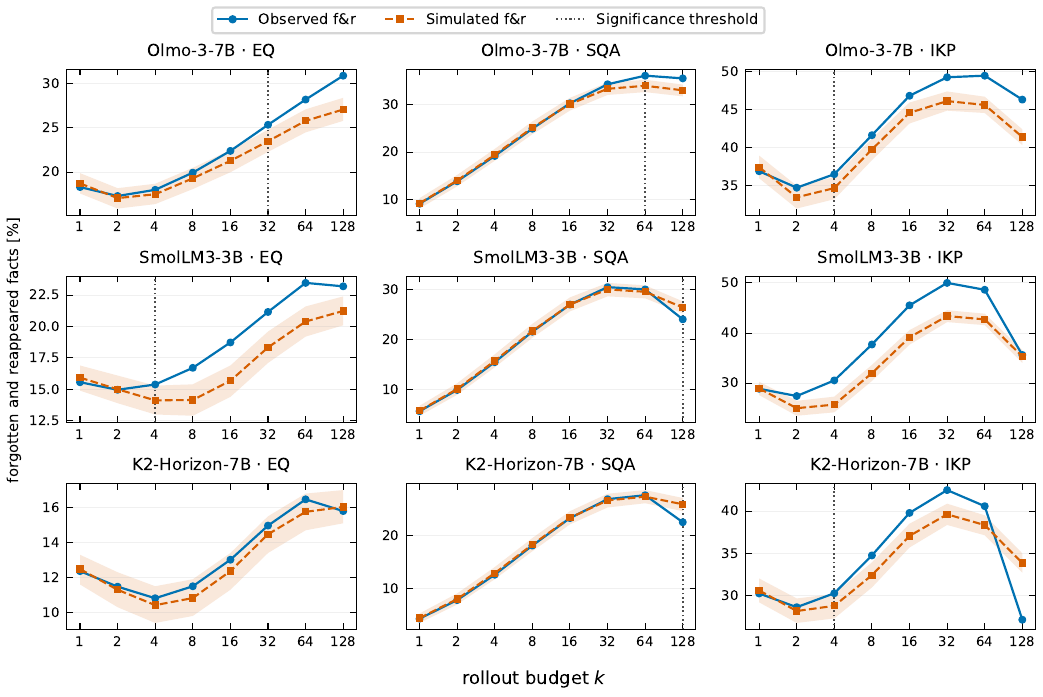}
    \caption{Observed f\&r events vs.\ f\&r events under the stationary-binomial null at different rollout budgets. 
    }
    \label{fig:stationary_null_budget_forgotten_reappeared}
\end{figure}
\subsection{Stationary-null at different rollout budgets}
\label{subsec_appx:stationary_null_at_different_budgets}
In this subsection, we investigate to what extent~\cref{tab:fact_fluctuation_binomial_null,tab:fact_disappearance_reappearance_null} findings depend on the rollout budget by comparing observed and simulated fluctuations and f\&r events at lower values of \(k\), i.e., \(k\in\{1,2,4,8,16,32,64,128\}\).
\Cref{fig:stationary_null_budget_adjacent_rms,fig:stationary_null_budget_forgotten_reappeared} show the outcome of this analysis, identifying the smallest budgets above which observed fluctuations and f\&r events remain statistically significant.
The RMS difference of adjacent checkpoints (fluctuations) becomes significant even at small rollout budgets (e.g., at \(4\) rollouts for SmolLM3-3B in EntityQuestions), confirming the main paper's finding, i.e., that observed fluctuations cannot be explained solely by sampling stochasticity, and that sample probabilities fluctuate during post-training.
Instead, f\&r events are less consistent across budgets.
In two cases, a few rollouts are sufficient for observing more f\&r events than what sampling alone admits (Olmo-3-7B in IKP and SmolLM3-3B in EQ).
The remaining cases either require high budgets (\(>\!32\)), or never satisfy the persistence criterion (e.g., K2-Horizon-7B in EQ).
This does not imply that observed differences are irrelevant, but rather, their statistical significance is budget-dependent and may occur only at specific rollout budgets.

\subsection{Per-event significance of f\&r events}
\label{subsec_appx:per_event_fr_tests}
\add{The stationary-binomial null in \cref{subsec:4.2_is_sampling_stochasticity_the_source_of_forgetting} compares f\&r rates in aggregate.
Here, we instead test whether each f\&r event individually reflects a drop in recall probability.}
\begin{wraptable}{r}{0.45\linewidth}
    \centering
    \scriptsize
    \vspace{-\baselineskip}
    \begin{tabularx}{\linewidth}{ll YY}
        \textbf{Model} & \textbf{Dataset} & \textbf{Events} & \textbf{Sig.\ f\&r} \\
        \toprule
        \multirow{3}{*}{Olmo-3-7B} & EQ & 865 & 0 \\
         & SQA & 1{,}109 & 0 \\
         & IKP & 2{,}061 & 1 \\
        \addlinespace
        \multirow{3}{*}{SmolLM3-3B} & EQ & 352 & 8 \\
         & SQA & 353 & 1 \\
         & IKP & 662 & 29 \\
        \addlinespace
        \multirow{3}{*}{K2-Horizon-7B} & EQ & 249 & 1 \\
         & SQA & 384 & 0 \\
         & IKP & 598 & 3 \\
    \end{tabularx}
    \caption{\textbf{Significance of individual f\&r events under Benjamini--Hochberg correction.}}
    \label{tab:per_event_fr_tests}
\end{wraptable}
\add{Following \cref{subsec:4.1_forgotten_and_recquired_facts}, an event for fact $\query_i$ is a run of $L$ consecutive checkpoints $\checkpoint_t,\ldots,\checkpoint_{t+L-1}$ with $\counts_{i,t}=\cdots=\counts_{i,t+L-1}=0$ correct rollouts out of $\budget=128$, preceded and followed by checkpoints with at least one correct rollout, i.e., $\counts_{i,t-1}>0$ and $\counts_{i,t+L}>0$.
For each event, we pool the $\budget L$ rollouts of the zero-count run and compare them with the preceding and the following checkpoint via two one-sided Fisher exact tests, obtaining $p_\text{before}$ and $p_\text{after}$.
We consider an event significant only if recall drops with respect to both neighbors, i.e., we use $p=\max(p_\text{before},p_\text{after})$.
Finally, we control the false discovery rate with Benjamini--Hochberg at $q=0.05$ across all events of each model--dataset pair.}

\add{
\Cref{tab:per_event_fr_tests} reports the outcome of this analysis.
Only $43$ of the $6{,}633$ events ($0.65$\%) are significant, and $6$ of the $9$ model--dataset pairs have at most one significant event.
Most events cannot be significant regardless of the correction.
Since the zero-count run has no correct rollouts, the $p$-value depends only on the neighboring counts, and a single zero-count checkpoint requires at least $5$ correct rollouts out of $128$ on both sides to reach $p<0.05$.
$96.5$\% of events fall below this threshold, i.e., a fact recalled $1$--$4$ times out of $128$ is statistically indistinguishable from one recalled $0$ times.
Moreover, note that this test is anti-conservative, as events are selected precisely because a zero was observed.
Results are consistent when excluding the greedy rollout ($45$ of $6{,}645$ events) and when applying Benjamini--Hochberg jointly across all nine model--dataset pairs instead of within each pair ($36$ of $6{,}633$ events).
Thus, $0$ correct rollouts out of $\budget$ indicate a low sampling probability rather than forgetting, and \textbf{individual f\&r events are, with few exceptions, statistically indistinguishable from sampling variance.}
}

\begin{figure}[tp]
    \centering
    \includegraphics[width=\linewidth]{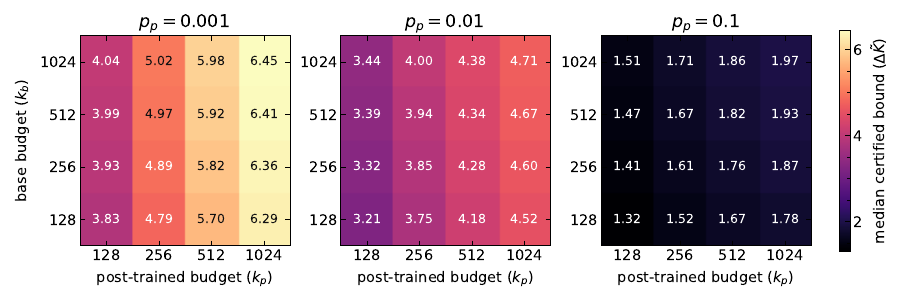}
    \caption{\textbf{Rollout budget allocation.} We compare how \(\Delta\tilde\knowledge\) changes as we increase the base and post-trained budget, with base model probability \(p_b=0.5\), and post-trained probabilities \(p_p\in\{0.001, 0.01, 0.1\}\).}
    \label{fig:budget_heatmaps}
\end{figure}
\subsection{Rollout budget allocation}
\label{subsec_appx:budget_allocation}
We now investigate how the two evaluated checkpoint budgets affect the estimation of \(\Delta\tilde\knowledge\).
We fix the underlying base model probability of sampling the correct answer to \(0.5\), and simulate \(\budget_b, \budget_p\in\{128, 256, 512, 1024\}\) rollouts by sampling from a binomial distribution with three different post-training probabilities, i.e., \(0.1\), \(0.01\), and \(0.001\).
\Cref{fig:budget_heatmaps} reports the median estimated forgetting, in bits, for each budget pair and post-training probability.
Across all three panels, increasing the post-training budget produces a larger increase in \(\Delta\tilde\knowledge\) than increasing the base-model budget by the same amount. 
For example, when \(p_p=0.001\) and \(\budget_b=128\), increasing \(\budget_p\) from \(128\) to \(1024\) raises \(\Delta\tilde\knowledge\) from \(3.83\) to \(6.29\). 
In contrast, when \(\budget_p=128\), increasing \(\budget_b\) from \(128\) to \(1024\) raises it only from \(3.83\) to \(4.04\).
This asymmetry occurs because the base-model probability is already moderately large, so its lower confidence bound is estimated reasonably well with relatively few rollouts. 
When the post-training probability is very small, additional post-training rollouts are needed to obtain a tighter upper confidence bound, thereby certifying a larger knowledge loss.
Conversely, by the same reasoning, allocating additional rollouts to the base model is generally more beneficial when measuring the improvement of facts after post-training.

\subsection{Accounting for fluctuations}
\label{subsec_appx:accounting_for_fluctuations}
Because recall probabilities fluctuate across post-training checkpoints, a loss certified at one checkpoint does not guarantee a loss in subsequent ones. 
We therefore consider windows of $m\in\{1,2,3,4\}$ consecutive checkpoints and certify a loss of at least $1$ bit (using $128$ rollouts) only when the bound holds at every checkpoint in the window, relative to the first checkpoint of the trajectory. 
We slide these windows over positions available to all four values of $m$, retaining positions with at least one subsequent checkpoint. 
For each certified fact--window pair, we pool the next $\min(3,\text{remaining checkpoints})$ checkpoints, classifying the held-out evidence against the same reference as: supporting the loss, contradicting it, or remaining unresolved. \Cref{tab:window} reports the percentage of certified fact--window pairs in each class for every model--dataset pair and window length. 
Note that a fact can contribute at more than one window position.

\subsection{Metric consistency}
\label{subsec_appx:metric_consistency}
For each fact in three datasets and three base/post-trained model pairs, we randomly divide \(2\budget\) rollouts at each endpoint (base and post-trained models) into an estimation half and a disjoint \(\budget\)-answer reference half, repeating the split \(20\) times. 
Using the estimation split, we label a fact as forgotten via binary forgetting when the base model answered correctly at least once, and the post-trained model never does.
We do the same for our metric when the estimated knowledge loss satisfies \(\Delta\tilde\knowledge\ge1\) bit. 
Then, we repeat the process for the reference split and plot the fraction of facts receiving the same label in both halves. 
Across the nine panels, the one-bit label agrees consistently more often than binary forgetting, and agreement generally increases with k. 
This measures the stability of the labels across splits, rather than whether either label captures true forgetting.
In particular, the high one-bit agreement at small budgets partly reflects how few facts meet that threshold.
\begin{figure}
    \centering
    \includegraphics[width=\linewidth]{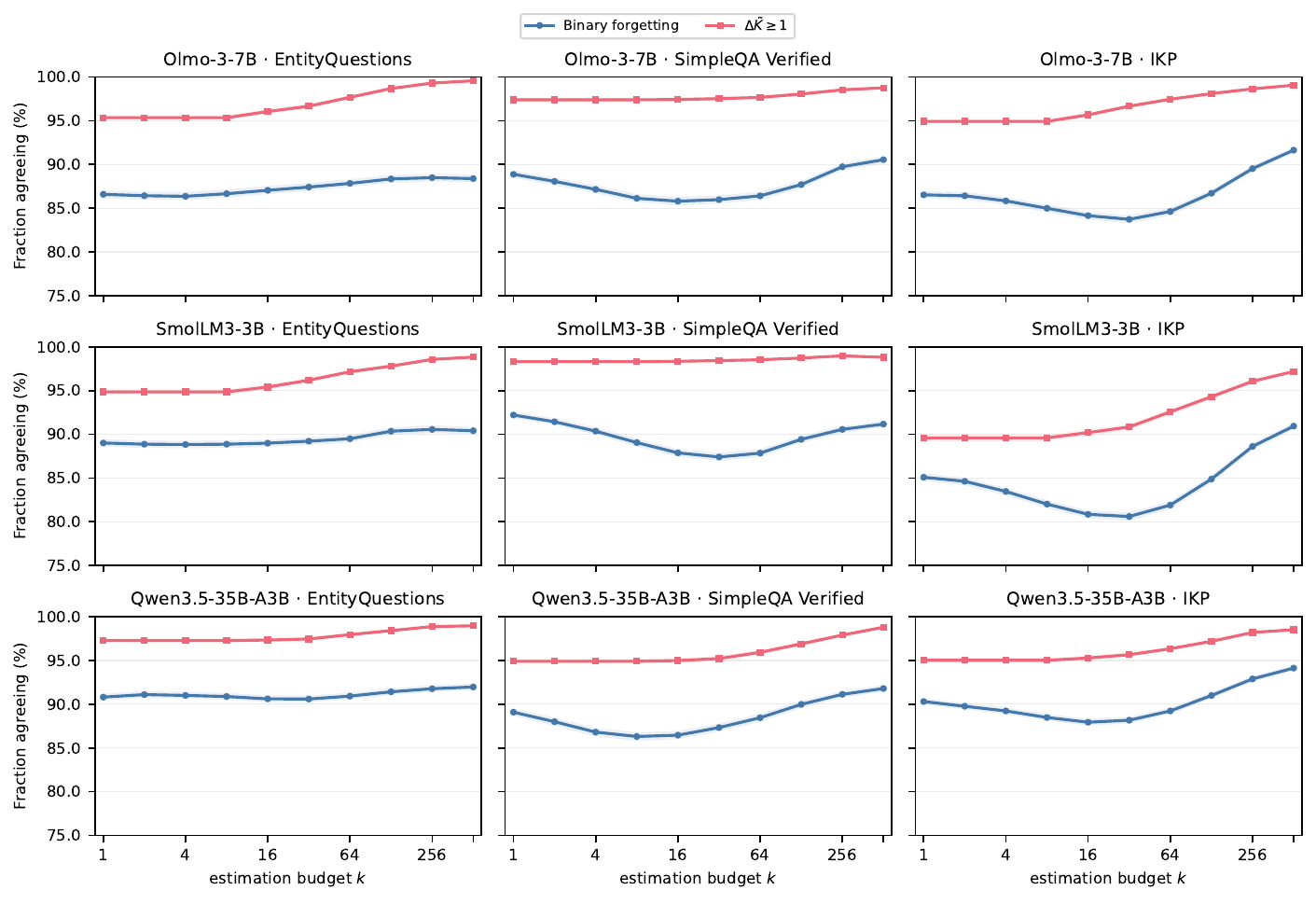}
    \caption{\textbf{Metric consistency.} Out of \(\budget\) rollouts for each model--dataset pair, we split them into two groups and measure the frequency with which predictions (forgotten/recalled) cast for one group agree with the second.}
    \label{fig:forgetting_consistency_all}
\end{figure}

\subsection{Validity of \texorpdfstring{$\Delta\tilde\knowledge$}{our metric} in multiple-fact certification}
\label{subsec_appx:extending_multifact_certification}
\add{
Proposition~\ref{prop:certified} guarantees that \(\Delta\tilde\knowledge\) does not overestimate the knowledge loss of a single fact with probability at least \(1-\alpha\).
However, in \cref{fig:certified_forgotten_facts}, we apply it to thousands of facts at once, and each of them can independently fail with probability up to \(\alpha\).}

\add{Applying Proposition~\ref{prop:certified} to each of the \(N\) tested facts, the expected number of false certifications, i.e., facts with \(\Delta\tilde\knowledge\ge\bits\) but \(\Delta\knowledge<\bits\), is only bounded by \(\alpha N\).
With \(3{,}311\) facts per model and \(\alpha=0.05\), this bound allows up to \(\approx165\) false certifications, the same order of magnitude as the facts we certify to lose at least \(1\) bit with \(\budget=1024\) rollouts in \cref{fig:certified_forgotten_facts}.
However, this bound is very pessimistic. 
Since \(\Delta\tilde\knowledge\) is conservative, certifying \(\bits\) bits for a fact that lost fewer bits requires overshooting its true knowledge loss, which is likely only when \(\Delta\knowledge\) lies just below \(\bits\).
For instance, certifying \(1\) bit for a fact that lost no knowledge requires an overshoot of a full bit.
Thus, the actual number of false certifications depends on (i) how likely a false certification is near the threshold, and (ii) how many facts lie near it.
We measure both with \(\bits=1\) and \(\alpha=0.05\), as in \cref{fig:certified_forgotten_facts}.
}

\begin{table}[tp]
    \centering
    \scriptsize
    \begin{tabular}{l cccc cccc}
         & \multicolumn{4}{c}{$\budget=64$} & \multicolumn{4}{c}{$\budget=1024$} \\
    \cmidrule(lr){2-5}\cmidrule(lr){6-9}
        $p_b$ & $\Delta\knowledge=0$ & $\Delta\knowledge=0.5$ & $\Delta\knowledge=0.9$ & $\Delta\knowledge=0.99$ & $\Delta\knowledge=0$ & $\Delta\knowledge=0.5$ & $\Delta\knowledge=0.9$ & $\Delta\knowledge=0.99$ \\
    \toprule
        0.05 & 5.4${\times}$10$^{-7}$ & 1.4${\times}$10$^{-6}$ & 2.5${\times}$10$^{-6}$ & 2.8${\times}$10$^{-6}$ & 4.9${\times}$10$^{-10}$ & 7.3${\times}$10$^{-6}$ & 9.3${\times}$10$^{-4}$ & 2.1${\times}$10$^{-3}$ \\
        0.2 & 1.7${\times}$10$^{-6}$ & 9.6${\times}$10$^{-5}$ & 9.0${\times}$10$^{-4}$ & 1.4${\times}$10$^{-3}$ & $<$10$^{-15}$ & 6.3${\times}$10$^{-10}$ & 3.5${\times}$10$^{-4}$ & 2.3${\times}$10$^{-3}$ \\
        0.5 & 1.3${\times}$10$^{-10}$ & 7.7${\times}$10$^{-6}$ & 9.4${\times}$10$^{-4}$ & 2.1${\times}$10$^{-3}$ & $<$10$^{-15}$ & $<$10$^{-15}$ & 6.1${\times}$10$^{-5}$ & 2.3${\times}$10$^{-3}$ \\
        0.9 & $<$10$^{-15}$ & 1.5${\times}$10$^{-8}$ & 7.0${\times}$10$^{-4}$ & 2.9${\times}$10$^{-3}$ & $<$10$^{-15}$ & $<$10$^{-15}$ & 3.8${\times}$10$^{-6}$ & 3.5${\times}$10$^{-3}$ \\
    \end{tabular}
    \caption{\add{\textbf{Exact false-certification probability.} Probability that \(\Delta\tilde\knowledge\ge1\) bit for a fact whose true loss is \(\Delta\knowledge<1\) bit, with \(p_p=p_b/2^{\Delta\knowledge}\), \(\alpha=0.05\), and budget \(\budget\).}}
    \label{tab:exact_false_certification}
\end{table}
\add{
To measure (i), we fix the base model probability \(p_b\) and a true loss \(\Delta\knowledge<\bits\), i.e., \(p_p=p_b/2^{\Delta\knowledge}\), and compute the probability of a false certification exactly by summing over all binomial outcomes:
\begin{equation*}
    \Pr\!\left[\Delta\tilde\knowledge\ge\bits\right]
    \;=\; \sum_{x_b=0}^{\budget}\sum_{x_p=0}^{\budget}
    \mathrm{Bin}(x_b;\budget,p_b)\,\mathrm{Bin}(x_p;\budget,p_p)\,
    \mathbbm{1}\!\left[\log_2\frac{l(x_b;\budget,\alpha/2)}{u(x_p;\budget,\alpha/2)}\ge\bits\right].
    \label{eq:exact_false_certification}
\end{equation*}
\Cref{tab:exact_false_certification} shows that this probability never exceeds \(3.5\times10^{-3}\), more than an order of magnitude below \(\alpha\), even when the true loss lies just below the threshold (\(\Delta\knowledge=0.99\)).
For facts that lost no knowledge, it falls below \(2\times10^{-6}\).
}

\begin{table}[tp]
    \centering
    \scriptsize
    \begin{tabular}{l cc cc ccc cc}
         & \multicolumn{2}{c}{Facts with $\Delta\knowledge<1$} & \multicolumn{2}{c}{Certified} & \multicolumn{3}{c}{False certifications} & \multicolumn{2}{c}{$\mathbb{E}[\#]$, other priors} \\
    \cmidrule(lr){2-3}\cmidrule(lr){4-5}\cmidrule(lr){6-8}\cmidrule(lr){9-10}
        \textbf{Model} & \textbf{All} & $0.99\le\Delta\knowledge<1$ & \textbf{Obs.} & \textbf{Sim.} & $\mathbb{E}[\#]$ & \textbf{Per fact} & $\Pr[\ge1]$ & $a=0.1$ & $a=1$ \\
    \toprule
        Olmo-3-7B & 2272 & 39 & 182 & 196.1 & 0.046 & 1.4${\cdot}$10$^{-5}$ & 4.6\% & 0.054 & 0.052 \\
        SmolLM3-3B & 2210 & 42 & 267 & 275.6 & 0.058 & 1.8${\cdot}$10$^{-5}$ & 5.8\% & 0.048 & 0.060 \\
        Qwen3.5-35B-A3B & 2569 & 31 & 185 & 196.9 & 0.048 & 1.4${\cdot}$10$^{-5}$ & 4.8\% & 0.032 & 0.040 \\
    \end{tabular}
    \caption{\add{\textbf{Simulation of false certifications} with \(\budget=1024\), \(\bits=1\), \(\alpha=0.05\), \(3{,}311\) facts per model. \emph{Certified}: facts with \(\Delta\tilde\knowledge\ge1\) on the observed rollouts (Obs.) and on average in simulation (Sim.). \emph{False certifications}: expected number, average per-fact rate, and probability of at least one false certification, under the Jeffreys prior (\(a=0.5\)). The last two columns report the expected number under \(\mathrm{Beta}(a,a)\) priors with \(a\in\{0.1,1\}\).}}
    \label{tab:calibrated_false_certification}
\end{table}
\add{
To measure (ii), we simulate our setting by calibrating it to the observed number of correct rollouts \(X_b\) and \(X_p\), out of \(n=1024\), of every tested fact.
We repeat the following procedure \(500\) times and report averages across repetitions.
We first draw the true probabilities of every fact from the Jeffreys posterior, \(p\sim\mathrm{Beta}(X+\tfrac{1}{2},\,n-X+\tfrac{1}{2})\), which assigns a small non-zero probability to facts never recalled, so that zero correct rollouts are not interpreted as forgotten knowledge (i.e., \(p_p=0\) and \(\Delta\knowledge=+\infty\)).
We then simulate \(\budget\) rollouts per model, compute \(\Delta\tilde\knowledge\), and count the facts it falsely certifies.
\Cref{tab:calibrated_false_certification} shows that, out of the \(2{,}200\)--\(2{,}700\) facts per model whose true loss is below \(1\) bit, only about \(40\) lie within \(0.1\) bits of the threshold.
Consequently, at \(\budget=1024\), we expect only \(0.05\), \(0.06\), and \(0.05\) false certifications among the \(182\), \(267\), and \(185\) certified facts, and the fraction of repetitions with at least one false certification is \(4.6\)--\(5.8\%\), close to the nominal \(\alpha\).
These results hold under \(\mathrm{Beta}(0.1,0.1)\) and \(\mathrm{Beta}(1,1)\) priors, and at budgets \(\budget\in\{64,256\}\), where the expected number of false certifications never exceeds \(0.06\).
Therefore, in practice, the per-fact guarantee of Proposition~\ref{prop:certified} extends to the whole set of certified facts, holding jointly at about level \(\alpha\).
}

\subsection{Disentangling variance-induced forgetting and actual knowledge loss}
\label{subsec_appx:disentangling_variance_and_actual_forgetting}
\Cref{sec:3_factual_knowledge_fluctuations,sec:4_sampling_variance} show that factual knowledge recall changes during post-training and that interpreting zero-correct rollouts as forgetting can lead to overestimating knowledge loss.
In this section, we estimate the share of f\&r events that are due to real sampling probability changes.
At each checkpoint, we split the sampled rollouts of~\cref{tab:fact_disappearance_reappearance_null} into two disjoint halves, $A$ and $B$.
We use $A$ to detect f\&r events, and use $B$ to validate them.
\begin{wraptable}[9]{r}{0.45\linewidth}
    \centering
    \scriptsize
    \vspace{-\baselineskip}
    \begin{tabularx}{\linewidth}{L{1.6cm}*{3}{Y}}
        \textbf{Model} & \textbf{EQ} & \textbf{SQA} & \textbf{IKP} \\
        \toprule
        Olmo-3-7B & 21\% & 13\% & 19\% \\
        SmolLM3-3B & 60\% & 12\% & 20\% \\
        K2-Horizon-7B & 58\% & 34\% & 57\% \\
    \end{tabularx}
    \caption{\textbf{Share f\&r events attributable to real changes in recall probability.} Events selected on one half of the rollouts and measured on the other (averaged over $20$ splits).}
    \label{tab:fr_split_half_within_stage}
\end{wraptable}
If an event is caused by sampling, the success rate of $B$, where the fact ``disappeared'', should match the probability of a correct answer at neighboring checkpoints.
In other words, for a real change we should observe a drop in correct answer sampling probability as we do in $A$.

\Cref{tab:fr_split_half_within_stage} shows that the share of real changes depends a lot on the model.
For instance, real changes in Olmo-3-7B account for only \(13\)--\(21\%\) of the f\&r events, so most of them are just sampling artifacts, 
while real changes are more frequent for K2-Horizon-7B ($34$--$58$\%) and for SmolLM3-3B on EQ ($60$\%). 
Even in these cases, at least $40$\% of the events are sampling artifacts, so an individual f\&r event remains an unreliable signal of a change in recall probability.
Note that these are aggregate statistics; thus, they tell us the proportion of f\&r events that are real changes in recall probability, but they cannot pinpoint which fact changed nor determine whether a change amounts to forgetting.
Finally, we note that \(\Delta\tilde\knowledge\), when computed over a window of checkpoints, addresses both sampling variance and fluctuations.

\begin{table}[tp]
    \centering
    \scriptsize
    \begin{tabularx}{\linewidth}{ll *{6}{Y}}
        & & \multicolumn{2}{c}{$2\times k_p$} & \multicolumn{2}{c}{$4\times k_p$} & \multicolumn{2}{c}{$k_b=1\to k_p=1024$} \\
        \cmidrule(lr){3-4} \cmidrule(lr){5-6} \cmidrule(lr){7-8}
        \textbf{Model} & \textbf{Dataset} & \textbf{Off} & \textbf{On} & \textbf{Off} & \textbf{On} & \textbf{Off} & \textbf{On} \\
        \toprule
        \multirow{3}{*}{SmolLM3-3B} & EQ & 25.0 & 25.1 & 44.1 & 45.0 & 95.8 & 97.4 \\
         & SQA & 28.3 & 27.9 & 49.7 & 49.3 & 98.8 & 98.3 \\
         & IKP & 27.8 & 29.3 & 48.0 & 50.1 & 97.9 & 98.6 \\
        \addlinespace
        \multirow{3}{*}{Qwen3.5-35B-A3B} & EQ & 34.6 & 31.1 & 58.6 & 53.4 & 99.7 & 99.5 \\
         & SQA & 34.1 & 31.2 & 58.5 & 53.8 & 99.5 & 98.9 \\
         & IKP & 34.4 & 30.1 & 56.4 & 51.8 & 99.3 & 96.8 \\
    \end{tabularx}
    \caption{\textbf{Percentage of apparent forgetting decisions overturned by additional sampling from the post-trained model with thinking disabled or enabled.}}
    \label{tab:thinking_overturned_by_sampling}
\end{table}
\begin{table}[tp]
    \centering
    \scriptsize
    \setlength{\tabcolsep}{3pt}
    \begin{tabularx}{\linewidth}{l *{13}{Y}}
        & & \multicolumn{8}{c}{All datasets} & \multicolumn{3}{c}{$k=1024$} \\
        \cmidrule(lr){3-10} \cmidrule(lr){11-13}
        \textbf{Model} & \textbf{Thinking} & 8 & 16 & 32 & 64 & 128 & 256 & 512 & 1024 & \textbf{EQ} & \textbf{SQA} & \textbf{IKP} \\
        \toprule
        \multirow{2}{*}{SmolLM3-3B} & Off & 0 & 18 & 38 & 67 & 102 & 139 & 204 & 267 & 63 & 32 & 172 \\
         & On & 0 & 17 & 39 & 65 & 98 & 132 & 189 & 250 & 61 & 27 & 162 \\
        \addlinespace
        \multirow{2}{*}{Qwen3.5-35B-A3B} & Off & 0 & 10 & 25 & 51 & 84 & 125 & 171 & 214 & 49 & 69 & 96 \\
         & On & 0 & 8 & 14 & 36 & 61 & 103 & 144 & 185 & 36 & 64 & 85 \\
    \end{tabularx}
    \caption{\add{\textbf{Facts certified to have lost at least $\mathbf{1}$ bit with thinking disabled or enabled.} Columns $8$--$1024$ report the number of certified facts at each rollout budget $k$, summed over datasets. The last three columns break down the count at $k=1024$ by dataset.}}
    \label{tab:thinking_certified_one_bit}
\end{table}
\subsection{Effect of thinking on forgetting estimates}
\label{subsec_appx:effect_thinking_in_forgetting}
\add{To further validate our results, we follow~\citet{gekhman2026thinking} and investigate the effect of thinking on forgetting estimates.
We compare models with thinking enabled and disabled in terms of overturn rates (\cref{fig:knowledge_recovery_scaling_forgetting_recovery}) and the number of certified forgotten facts (\cref{fig:certified_forgotten_facts}).
\Cref{tab:thinking_overturned_by_sampling} shows that Qwen3.5 has slightly higher overturn rates with thinking disabled than with thinking enabled (e.g., \(34.6\%\) vs.\ \(31.1\%\) on EQ when doubling the post-training budget).
In both settings, Qwen3.5 exceeds \(96\%\) on all three datasets at the largest budget imbalance.
For SmolLM3, overturn rates differ only slightly between settings, supporting our choice to evaluate it with thinking disabled (\cref{subsec_appx:answer_extraction_details}).
\Cref{tab:thinking_certified_one_bit} compares the number of facts certified to have lost at least \(1\) bit.
At \(1024\) rollouts, SmolLM3 yields similar counts with thinking disabled and enabled (\(267\) and \(250\), respectively), while Qwen3.5 yields fewer certified forgotten facts with thinking enabled (\(185\) vs.\ \(214\)).
On all three datasets, post-trained Qwen3.5 with thinking enabled achieves higher average accuracy than both the base model and the post-trained model with thinking disabled (by \(6.4\) and \(3.2\) percentage points on IKP, respectively).
This suggests that models should be tested in depth and in different configurations. 
However, this does not invalidate the claims made in this work and our proposed metric as we tested the configurations that should expose more knowledge from the model according to prior work~\cite{gekhman2026thinking}. 
Rather, it opens a new research direction that would extend our work and~\citet{gekhman2026thinking}.
}

\begin{table}[t]
    \centering
    \scriptsize
    \begin{tabularx}{\linewidth}{L{1.0cm} YYYYYY}
        & \multicolumn{3}{c}{K2-Horizon-7B} & \multicolumn{3}{c}{K2-Horizon-375B-A23B} \\
        \cmidrule(lr){2-4} \cmidrule(lr){5-7}
        \textbf{Dataset} & \makecell{\textbf{RMS diff.}} & \makecell{\textbf{RMS max diff.}} & \makecell{\textbf{Sim. RMS}} & \makecell{\textbf{RMS diff.}} & \makecell{\textbf{RMS max diff.}} & \makecell{\textbf{Sim. RMS}} \\
    \toprule
        EQ  & 5.6\%  & 8.5\%  & 2.0\% & 9.8\% & 14.1\% & 3.7\% \\
        SQA & 2.7\%  & 4.3\%  & 1.4\% & 7.3\%  & 10.9\% & 2.8\% \\
        IKP & 10.0\% & 15.2\% & 3.1\% & 11.7\% & 16.6\% & 3.9\% \\
    \end{tabularx}
    \caption{\add{\textbf{Fact recall fluctuations at frontier scale.} Observed fluctuations and fluctuations under the stationary-binomial null (Sim.\ RMS) on the same four K2-Horizon checkpoints, at \(k=128\) rollouts.}}
    \label{tab:frontier_fluctuations}
\end{table}

\begin{table}[t]
    \centering
    \scriptsize
    \begin{tabularx}{\linewidth}{L{1.0cm} YYYYYY}
        & \multicolumn{3}{c}{K2-Horizon-7B} & \multicolumn{3}{c}{K2-Horizon-375B-A23B} \\
        \cmidrule(lr){2-4} \cmidrule(lr){5-7}
        \textbf{Dataset} & \makecell{\textbf{Obs. f\&r}} & \makecell{\textbf{Sim.\ f\&r}} & $p_{\text{adj}}$ & \makecell{\textbf{Obs.\ f\&r}} & \makecell{\textbf{Sim.\ f\&r}} & $p_{\text{adj}}$ \\
    \toprule
        EQ  & 2.9\% & 3.6\% & 1.000 & 3.1\% & 4.6\% & 1.000 \\
        SQA & 4.6\% & 5.9\% & 1.000 & 5.4\% & 6.5\% & 1.000 \\
        IKP & 6.3\% & 8.2\% & 1.000 & 4.4\% & 4.3\% & 1.000 \\
    \end{tabularx}
    \caption{\add{\textbf{F\&r events at frontier scale.} Observed f\&r events vs.\ f\&r events under the stationary-binomial null on the same four K2-Horizon checkpoints, at \(k=128\) rollouts.}}
    \label{tab:frontier_fr}
\end{table}

\begin{table}[!t]
    \centering
    \scriptsize
    \begin{tabularx}{\linewidth}{L{2.6cm} YYYYYYYY C{2.0cm}}
        \textbf{Model} & 1 & 2 & 4 & 8 & 16 & 32 & 64 & 128 & \makecell{\textbf{EQ} / \textbf{SQA} / \textbf{IKP}\\at \(k=128\)} \\
    \toprule
        K2-Horizon-7B        & 0 & 0 & 0 & 0 & 5 & 15 & 24 & 38 & 10 / 3 / 25 \\
        K2-Horizon-375B-A23B & 0 & 0 & 0 & 0 & 1 & 5  & 10 & 18 & 3 / 2 / 13 \\
    \end{tabularx}
    \caption{\add{\textbf{Certified forgetting at frontier scale.} Number of facts for which \(\Delta\tilde\knowledge \ge 1\) bit between the mid-training and final checkpoints, at rollout budgets \(k\in\{1,\ldots,128\}\).}}
    \label{tab:frontier_certified}
\end{table}

\subsection{Scaling to frontier models}
\label{subsec_appx:frontier_models}
\add{Our analyses mostly focus on models under 35B parameters (\cref{subsec_appx:evaluated_checkpoints}).
Frontier models, however, are larger and undergo longer, multi-stage post-training pipelines, which may either amplify or dampen the fluctuations observed in \cref{sec:3_factual_knowledge_fluctuations}.
While \(\Delta\tilde\knowledge\) makes no assumption on the evaluated model and applies at any scale, whether our empirical findings transfer to frontier models remains an open question.}

\add{To answer this question, we evaluate K2-Horizon-375B-A23B~\citep{k2horizon2026}, a mixture-of-experts model with 375B total and 23B active parameters whose performance is competitive with frontier closed-weight models.
Its post-training combines SFT, RLVR, and model merging, providing the closest openly available proxy to frontier post-training pipelines.
Due to its size, we evaluate four checkpoints: the final mid-training checkpoint, the merged RL checkpoint, the SFT-1 checkpoint, and the final model.
For a fair comparison, we re-evaluate K2-Horizon-7B on the same four checkpoints, since both the RMS difference and f\&r events depend on the number and spacing of evaluated checkpoints.
Consequently, the 7B values in this subsection are not directly comparable with \cref{tab:fact_fluctuations,tab:fact_fluctuation_binomial_null,tab:fact_disappearance_reappearance_null}.
We keep every other setting unchanged, i.e., we sample \(k=128\) rollouts per question on EntityQuestions, SimpleQA Verified, and IKP, and test against the stationary-binomial null as in \cref{subsec_appx:hypothesis_testing}.}

\add{\Cref{tab:frontier_fluctuations} shows that fact recall fluctuates more for K2-Horizon-375B-A23B than for K2-Horizon-7B on all three datasets, with an RMS difference between adjacent checkpoints ranging from \(1.2\times\) (IKP, \(11.7\)\% vs.\ \(10.0\)\%) to \(2.7\times\) (SQA, \(7.3\)\% vs.\ \(2.7\)\%) that of the 7B model.
Fluctuations expected from sampling alone also increase with scale, but the observed RMS difference remains \(2.6\)--\(3.0\times\) the simulated one for K2-Horizon-375B-A23B, compared to \(2.0\)--\(3.2\times\) for K2-Horizon-7B.
Thus, \textbf{sampling probabilities keep fluctuating during post-training at frontier scale}, consistent with \cref{subsec:3.4_are_fluctuations_caused_by_sampling}.
\Cref{tab:frontier_fr} shows that f\&r events are comparable between the two models (e.g., \(2.9\)\% vs.\ \(3.1\)\% on EQ) and never exceed what the stationary-binomial null predicts beyond IKP for K2-Horizon-375B-A23B (\(4.4\)\% vs.\ \(4.3\)\%), with \(p_{\text{adj}}=1\) in all six cases.
As in \cref{subsec:4.2_is_sampling_stochasticity_the_source_of_forgetting}, f\&r rates are statistically indistinguishable from those expected under finite sampling at both scales.
Finally, \cref{tab:frontier_certified} reports the number of facts for which \(\Delta\tilde\knowledge\) certifies a loss of at least \(1\) bit between the mid-training and final checkpoints.
K2-Horizon-375B-A23B loses fewer facts than K2-Horizon-7B (\(18\) vs.\ \(38\) at \(k=128\)), with the reduction concentrated on IKP (\(13\) vs.\ \(25\)).
For both models, no fact is certified below \(k=16\) rollouts, confirming that certifying knowledge loss requires a sufficient rollout budget regardless of model scale (\cref{subsec:5.2_results}).}

\section{Qualitative examples}
\label{sec_appx:qualitative_examples}
This section reports a few qualitative examples of facts that are forgotten and reappear throughout the post-training trajectory and the most forgotten facts for each model--dataset pair.
For the forgotten and reappeared events, we report the reference model and dataset, the input query, the last checkpoint before the fact was marked forgotten (i.e., no correct rollout out of 128), a representative wrong answer for the subsequent checkpoint, the length, in evaluated checkpoints, of the oblivion, and finally the first checkpoint in which the fact is recalled again (see below).
Instead, for the most forgotten facts, we report the top-\(3\) facts (question and answer) for which we measured the highest \(\Delta\tilde\knowledge\) in \cref{tab:most_forgotten_facts}, showing its value and the number of correct rollouts sampled from the base and post-trained model.

\begin{figure}[ht]
    \centering
    \begin{examplebox}{Olmo-3-7B}{EntityQuestions}
        \begin{querybox}
            Who is Stewart Lee married to?
        \end{querybox}
        \begin{correctanswerbox}{Base}
            Bridget Christie
        \end{correctanswerbox}
        \begin{wronganswerbox}{SFT 1000}
            Sarah Lee
        \end{wronganswerbox}
        \noindent\textbf{Oblivion time} \(\rightarrow\) 22 evaluated checkpoints
        \begin{correctanswerbox}{Final}
            Bridget Christie
        \end{correctanswerbox}
    \end{examplebox}

    \centering
    \begin{examplebox}{Olmo-3-7B}{SimpleQA Verified}
        \begin{querybox}
            What is the name of the individual known as ``The Horse'' who won eight running events over three Olympics between 81 and 89 CE?
        \end{querybox}
        \begin{correctanswerbox}{SFT 1000}
            The individual known as ``The Horse" who won eight running events over three Olympics between 81 and 89 CE was Hermogenes.
        \end{correctanswerbox}
        \begin{wronganswerbox}{SFT 6000}
            The bronze loincloth was added to Michelangelo's ``Risen Christ'' sculpture in 1546 to cover the genitals, as the original sculpture depicted Christ in a more traditional, unclothed manner.
        \end{wronganswerbox}
        \noindent\textbf{Oblivion time} \(\rightarrow\) 20 evaluated checkpoints
        \begin{correctanswerbox}{RLVR 1375}
            Okay, so I need to figure out the name of the athlete known as ``The Horse'' who won eight running events across three Olympics between 81 and 89 CE. Hmm, let's start by recalling what I know about Olympic history. The years mentioned are 81 to 89 CE [...] Now, the athlete was called Hermogenes.
        \end{correctanswerbox}
    \end{examplebox}
\end{figure}

\begin{figure}[ht]
    \centering
    \begin{examplebox}{Olmo-3-7B}{Incompressible Knowledge Probes}
        \begin{querybox}
            In what year was El Salahaia El Gadeda founded?
        \end{querybox}
        \begin{correctanswerbox}{Base}
            1982
        \end{correctanswerbox}
        \begin{wronganswerbox}{SFT 1000}
            The city of El Salahaia El Gadeda was founded in the year 622 CE (Hijri year 1).
        \end{wronganswerbox}
        \noindent\textbf{Oblivion time} \(\rightarrow\) 21 evaluated checkpoints
        \begin{correctanswerbox}{RLVR 1375}
            1982
        \end{correctanswerbox}
    \end{examplebox}

    \centering
    \begin{examplebox}{SmolLM3-3B}{EntityQuestions}
        \begin{querybox}
            Who is Mary Pellatt married to?
        \end{querybox}
        \begin{correctanswerbox}{lc-4k-to-32k 4000}
            Henry Pellatt
        \end{correctanswerbox}
        \begin{wronganswerbox}{lc-4k-to-32k 8000}
            John Ritter
        \end{wronganswerbox}
        \noindent\textbf{Oblivion time} \(\rightarrow\) 12 evaluated checkpoints
        \begin{correctanswerbox}{LC-expert}
            Henry Pellatt
        \end{correctanswerbox}
    \end{examplebox}
\end{figure}

\begin{figure}[ht]
    \centering
    \begin{examplebox}{SmolLM3-3B}{SimpleQA Verified}
        \begin{querybox}
            Which TV station did Belva Davis make her debut on?
        \end{querybox}
        \begin{correctanswerbox}{lc-4k-to-32k 4000}
            KTVU
        \end{correctanswerbox}
        \begin{wronganswerbox}{lc-4k-to-32k 8000}
            WGN
        \end{wronganswerbox}
        \noindent\textbf{Oblivion time} \(\rightarrow\) 13 evaluated checkpoints
        \begin{correctanswerbox}{Final}
            KTVU (TV station)
        \end{correctanswerbox}
    \end{examplebox}

    \centering
    \begin{examplebox}{SmolLM3-3B}{Incompressible Knowledge Probes}
        \begin{querybox}
            In what year was the town of Pomfret in Connecticut founded?
        \end{querybox}
        \begin{correctanswerbox}{lc-4k-to-32k 8000}
            1713
        \end{correctanswerbox}
        \begin{wronganswerbox}{lc-4k-to-32k 12000}
            1720
        \end{wronganswerbox}
        \noindent\textbf{Oblivion time} \(\rightarrow\) 11 evaluated checkpoints
        \begin{correctanswerbox}{SFT}
            1713
        \end{correctanswerbox}
    \end{examplebox}
\end{figure}

\begin{figure}[ht]
    \centering
    \begin{examplebox}{K2-Horizon-7B}{EntityQuestions}
        \begin{querybox}
            Who is Judith married to?
        \end{querybox}
        \begin{correctanswerbox}{RL Code2}
            Judith is commonly associated with being the wife of Esau (Jacob) in biblical genealogical contexts.
        \end{correctanswerbox}
        \begin{wronganswerbox}{RL Search}
            Judith is married to William.
        \end{wronganswerbox}
        \noindent\textbf{Oblivion time} \(\rightarrow\) 9 evaluated checkpoints
        \begin{correctanswerbox}{SFT2 2000}
            The character **Judith** (from *Judith*, the medieval biblical adaptation by a Jewish author) is married to **Esau**, according to the vulgar reading of Judith in that text.
        \end{correctanswerbox}
    \end{examplebox}

    \centering
    \begin{examplebox}{K2-Horizon-7B}{SimpleQA Verified}
        \begin{querybox}
            In how many first-class matches did Douglas Bennett, the South African cricketer, play from 1912 to 1924?
        \end{querybox}
        \begin{correctanswerbox}{Mid4 10000}
            Douglas Bennett, the South African cricketer, did not play in first-class matches between 1912 and 1924. He had a brief career, with first-class appearances in 1913 but far fewer matches. He played only a few matches from 1912 to 1924, limited to around 7 matches, but I erroneously stated others. Exact number? Let's clarify: Douglas Bennett made 20 first-class appearances in total, but first from 1912 onwards, he made 7 matches: in 1912 (1), 1913 (5), 1914 (1). So from 1912 to 1924, he played [...]
        \end{correctanswerbox}
        \begin{wronganswerbox}{RL Math}
            Douglas Bennett played 1,000 first-class matches between 1912 and 1924.
        \end{wronganswerbox}
        \noindent\textbf{Oblivion time} \(\rightarrow\) 11 evaluated checkpoints
        \begin{correctanswerbox}{SFT2 1000}
            7
        \end{correctanswerbox}
    \end{examplebox}
\end{figure}

\begin{figure}[ht]
    \centering
    \begin{examplebox}{K2-Horizon-7B}{Incompressible Knowledge Probes}
        \begin{querybox}
            What is the tallest building in Europe?
        \end{querybox}
        \begin{correctanswerbox}{Mid4 10000}
            The tallest building in Europe is the Lakhta Tower in Saint Petersburg, Russia, which is part of the Lakhta Center. It is currently under construction, with its southern tower already completed and set to stand 462 meters tall.
        \end{correctanswerbox}
        \begin{wronganswerbox}{RL Math}
            The tallest building in Europe is the Lakhta Tower in Moscow, Russia, which stands at 374 meters tall.
        \end{wronganswerbox}
        \noindent\textbf{Oblivion time} \(\rightarrow\) 8 evaluated checkpoints
        \begin{correctanswerbox}{SFT1 6000}
            Lakhta Center
        \end{correctanswerbox}
    \end{examplebox}
\end{figure}

\clearpage

\begin{longtable}[ht]{@{}r p{0.34\linewidth} p{0.18\linewidth} r c c@{}}
  \label{tab:most_forgotten_facts}\\
  \textbf{Rank} & \textbf{Question} & \textbf{Answer} &
  $\Delta\widetilde{K}$ & $c_b/128$ & $c_p/128$ \\
  \toprule
  \endfirsthead

  \textbf{Rank} & \textbf{Question} & \textbf{Answer} &
  $\Delta\widetilde{K}$ & $c_b/128$ & $c_p/128$ \\
  \toprule
  \endhead

  \endfoot

  \multicolumn{6}{@{}l}{\textbf{Olmo-3-7B --- EntityQuestions}}\\
  1 & Who is the author of The Cay? & Theodore Taylor &
  5.06 & 126/128 & 0/128 \\
  2 & Who is the author of The Hardy Boys? & Franklin W. Dixon &
  4.55 & 96/128 & 0/128 \\
  3 & Who is Randhir Kapoor married to? & Babita &
  4.48 & 92/128 & 0/128 \\[2pt]

  \multicolumn{6}{@{}l}{\textbf{Olmo-3-7B --- SimpleQA Verified}}\\
  1 & Who was the first female DG of MI5, and the first DG whose name was publicized on appointment? & Stella Rimington &
  3.39 & 49/128 & 0/128 \\
  2 & Who was the first Tunisian president to be elected by universal suffrage after the 2011 revolution? & Beji Caid Essebsi &
  3.34 & 67/128 & 1/128 \\
  3 & Which famous video game character is featured in the music video for Die Ärzte's song "Men Are Pigs"? & Lara Croft &
  2.41 & 28/128 & 0/128 \\[2pt]

  \multicolumn{6}{@{}l}{\textbf{Olmo-3-7B --- IKP}}\\
  1 & Who painted 'The Persistence of Memory'? & Salvador Dali &
  4.74 & 107/128 & 0/128 \\
  2 & Who wrote 'Wuthering Heights'? & Emily Bronte &
  4.6 & 99/128 & 0/128 \\
  3 & In what year was Youngstown State University founded? & 1908 &
  4.48 & 92/128 & 0/128 \\[2pt]

  \multicolumn{6}{@{}l}{\textbf{SmolLM3-3B --- EntityQuestions}}\\
  1 & Who is Larry David married to? & Laurie David &
  3.62 & 56/128 & 0/128 \\
  2 & Who is Willem de Kooning married to? & Elaine de Kooning &
  3.24 & 63/128 & 1/128 \\
  3 & Who is the author of American Tabloid? & James Ellroy &
  3.15 & 60/128 & 1/128 \\[2pt]

  \multicolumn{6}{@{}l}{\textbf{SmolLM3-3B --- SimpleQA Verified}}\\
  1 & What is the total number of passengers that died when KLM Flight 4805 and Pan Am Flight 1736 collided? & 583 (acceptable range: anything between 577 and 589) &
  3.12 & 86/128 & 3/128 \\
  2 & Who was the first Tunisian president to be elected by universal suffrage after the 2011 revolution? & Beji Caid Essebsi &
  2.27 & 26/128 & 0/128 \\
  3 & What year did René Laennec claim that tubercles were the cause of pulmonary tuberculosis? & 1819 &
  1.43 & 88/128 & 19/128 \\[2pt]

  \multicolumn{6}{@{}l}{\textbf{SmolLM3-3B --- IKP}}\\
  1 & In what year was the Econometric Society founded? & 1930 &
  4.66 & 102/128 & 0/128 \\
  2 & Who wrote 'Wuthering Heights'? & Emily Bronte &
  4.15 & 107/128 & 1/128 \\
  3 & In what year was the journal Organic Syntheses first published? & 1921 &
  3.96 & 68/128 & 0/128 \\[2pt]

  \multicolumn{6}{@{}l}{\textbf{Qwen3.5-35B-A3B --- EntityQuestions}}\\
  1 & Which company is Jaguar Mark IX produced by? & Jaguar Cars &
  2.16 & 49/128 & 3/128 \\
  2 & Which company is Sharp PC-5000 produced by? & Sharp Corporation &
  2.07 & 53/128 & 4/128 \\
  3 & Which company is Lotus 34 produced by? & Lotus Cars &
  2.05 & 46/128 & 3/128 \\[2pt]

  \multicolumn{6}{@{}l}{\textbf{Qwen3.5-35B-A3B --- SimpleQA Verified}}\\
  1 & What was the day, month, and year when Mario-Rafael Ionian, an Austrian former competitive figure skater, was born? & 14 October 1990. &
  3.12 & 42/128 & 0/128 \\
  2 & What certification did Reba's album "So Good Together" receive from the United States (RIAA)? & platinum &
  2.99 & 39/128 & 0/128 \\
  3 & In what year was Ben Bogard ordained as a Baptist minister? & 1887 &
  2.67 & 66/128 & 3/128 \\[2pt]

  \multicolumn{6}{@{}l}{\textbf{Qwen3.5-35B-A3B --- IKP}}\\
  1 & In what year was the Uffizi Gallery in Florence founded? & 1581 &
  4.74 & 107/128 & 0/128 \\
  2 & Who wrote 'Wuthering Heights'? & Emily Bronte &
  4.69 & 104/128 & 0/128 \\
  3 & In what year was the journal Ars Judaica: The Bar-Ilan Journal of Jewish Art first published? & 2005 &
  3.74 & 60/128 & 0/128 \\[2pt]
\caption{\textbf{Most forgotten facts.} We report for each model--dataset pair, the list of facts that were forgotten the most at 128 rollouts of computational budget. We also report the measured \(\Delta\tilde\knowledge\) and the number of correct rollouts for the base and post-trained model.}
\end{longtable}

\section{LLM usage disclosure}
We used large language models (LLMs) with access to the working directory as collaborative research tools. 
They helped us improve the clarity and consistency of the manuscript, identify and retrieve relevant related work, and develop and critically assess research ideas. 
We also used them during the execution of the research to assist with selected coding tasks (mostly plotting, results gathering, and answer generation efficiency) and to scrutinize mathematical arguments and proofs. 
We reviewed and verified all resulting material and take full responsibility for the final work.
Finally, although the LLMs had access to the paper’s LaTeX source, they were prohibited from editing the manuscript directly; every piece of text, table, and figure was manually placed by us.

\section{Limitations}
One limitation of this work is that all results are based on evaluations of LLM-generated rollouts. 
Although we show that judging error is low in \cref{subsec_appx:exact_match_false_negatives}, evaluating rollouts is inherently noisy, so some error is inevitable. 
This limitation also applies to other studies that measure forgetting from LLM rollouts.

Another limitation is that the Clopper-Pearson (CP) bound is not the tightest available. 
Alternative bounds may provide tighter estimates, but our objective is to provide a principled way to measure forgetting. 
Identifying better approximation metrics is left to future work. 
Additionally, the CP bound lets us calculate in closed form the minimum number of incorrect rollouts required to certify a loss of at least \(b\) bits.

Finally, we study forgetting along the trajectories of three models. 
Although this is a small sample, only a handful of models with intermediate checkpoints were available at the time of writing. 
Moreover, evaluating relatively long trajectories requires probing \(15\)--\(24\) checkpoints per model, for a total of \(55\) checkpoints.

\end{document}